\documentclass[]{style}

\usepackage{graphicx}
\usepackage{float}
\usepackage{caption}

\usepackage{array}
\usepackage{booktabs}
\usepackage{multirow}
\usepackage{makecell}
\usepackage{longtable}

\usepackage[table]{xcolor}
\definecolor{headergray}{gray}{0.90}
\definecolor{rowgray}{gray}{0.95}
\definecolor{agentColor}{RGB}{0, 51, 153}
\definecolor{assistColor}{RGB}{128, 0, 128}
\definecolor{failRed}{RGB}{200, 0, 0}
\definecolor{jsonKey}{RGB}{0, 100, 0}
\definecolor{strColor}{RGB}{42, 0, 255}
\definecolor{codebg}{RGB}{245,246,247}
\definecolor{codeframe}{RGB}{200,200,200}

\usepackage{amsmath}
\usepackage{amssymb}
\usepackage{mathtools}
\usepackage{amsthm}

\usepackage{fontawesome5}
\usepackage{inconsolata}
\usepackage{microtype}
\usepackage{pifont}
\newcommand{\xmark}{\text{\ding{55}}}

\usepackage{enumitem}
\usepackage{ragged2e}
\usepackage{eso-pic}

\usepackage{algorithm}
\usepackage{algpseudocode}

\usepackage[most]{tcolorbox}

\usepackage[toc,page,header]{appendix}

\usepackage{hyperref}

\AddToShipoutPictureBG*{%
  \AtPageUpperLeft{%
    \raisebox{-1.0cm}{\makebox[\paperwidth][c]{%
      \parbox{0.85\textwidth}{\centering\footnotesize\color{gray}%
        This work has been submitted to the IEEE for possible publication.
        Copyright may be transferred without notice, after which this version may no longer be accessible.%
      }%
    }}%
  }%
}

\theoremstyle{plain}

\theoremstyle{definition}

\theoremstyle{remark}

\definecolor{appPromptTitle}{HTML}{C7DFE9}
\definecolor{appPromptBody}{HTML}{EFF6FA}
\definecolor{appPromptBorder}{HTML}{7D9099}
\definecolor{appPlaceholder}{HTML}{956000}

\newtcolorbox{appendixprompt}[1]{
	enhanced standard,
	breakable,
	colback=appPromptBody,
	colbacktitle=appPromptTitle,
	colframe=appPromptBorder,
	coltitle=black,
	fonttitle=\bfseries,
	fontupper=\small,
	title={#1},
	boxrule=0.6pt,
	arc=3mm,
	left=9pt,
	right=9pt,
	top=7pt,
	bottom=7pt,
	toptitle=4pt,
	bottomtitle=4pt,
	before skip=10pt,
	after skip=10pt
}

\usepackage{amsmath,amsfonts,bm}

\def\eqref#1{equation~\ref{#1}}

\def\1{\bm{1}}

\def\vtheta{{\bm{\theta}}}

\def\vc{{\bm{c}}}

\def\vp{{\bm{p}}}

\def\vs{{\bm{s}}}

\def\vv{{\bm{v}}}

\def\vy{{\bm{y}}}
\def\vz{{\bm{z}}}

\def\mK{{\bm{K}}}

\def\mQ{{\bm{Q}}}

\def\mV{{\bm{V}}}
\def\mW{{\bm{W}}}

\def\mZ{{\bm{Z}}}

\DeclareMathAlphabet{\mathsfit}{\encodingdefault}{\sfdefault}{m}{sl}
\SetMathAlphabet{\mathsfit}{bold}{\encodingdefault}{\sfdefault}{bx}{n}

\def\sB{{\mathbb{B}}}

\def\sD{{\mathbb{D}}}

\def\sV{{\mathbb{V}}}

\newcommand{\E}{\mathbb{E}}

\newcommand{\R}{\mathbb{R}}

\newcommand{\KL}{D_{\mathrm{KL}}}

\title{Generative Co-Evolution: Rethinking Weakly-Supervised Video Highlight Detection in the MLLM Era}

\renewcommand{\authorlist}{%
  \authorfont\sffamily\bfseries
  Shichao Li$^{2,\dag}$, Xinyu Li$^{1,\dag}$, Jinghang Li$^{3}$
}

\affiliation[1]{Shanghai Jiao Tong University}
\affiliation[2]{ByteDance}
\affiliation[3]{Hunan University}

\contribution[\dag]{Equal Contribution}

\abstract{
Weakly-supervised video highlight detection (WSVHD) aims to localize highlight moments using only video-level labels. While Multimodal Large Language Models (MLLMs) possess strong reasoning capabilities, adapting them to WSVHD remains underexplored and is severely bottlenecked by sparse supervision and complex topic semantics. Conventional supervised fine-tuning (SFT) struggles under this signal scarcity, whereas semi-supervised approaches are constrained by static unlabeled datasets and laborious manual curation that stall rapid model iteration. To address this problem, we introduce a novel generative-adversarial post-training framework that drives MLLM performance improvement for WSVHD without human-curated unlabeled data. Rather than relying on isolated multiple instance learning, we introduce a generative model that co-evolves with the MLLM using an efficient video synthesis tool. Through parameter updates guided by Group Relative Policy Optimization (GRPO), the generative model moves beyond a static data generator and synthesizes realistic, topic-relevant training video clips to increase the MLLM's discriminative capability for WSVHD. Extensive experiments demonstrate that our co-evolutionary paradigm consistently outperforms standard supervised fine-tuning and classical semi-supervised learning, establishing new state-of-the-art performance for WSVHD across three public benchmarks. Code will be made publicly available.
}
\checkdata[\faEnvelope~Contact]{nicholas.li@connect.ust.hk}

\begin{document}

\maketitle

\section{Introduction}
\label{sec:intro}

The daily proliferation of video content—evidenced by over 500 hours of video uploaded to YouTube every minute\footnote{\url{https://www.youtube.com/howyoutubeworks/product-features/search/}}—has created a pressing need for automatic video understanding and editing. On the production side, content creators require automated ways to extract highlight clips from raw footage. On the consumption side, viewers demand quick access to the most compelling moments of long-form media. To address this need, video highlight detection (VHD) delivers substantial commercial value by developing algorithms~\citep{sun2014ranking, moon2023query, xiao2024bridging, li2025comprehensive, gordeev2026saliency} that localize watch-worthy video segments automatically.

As a critical task in video understanding, learning-based VHD has been studied extensively over the past decade, including fully-supervised and weakly-supervised methods. The former rely on precise temporal boundary annotations, which are prohibitively expensive to collect and bottleneck rapid model iteration. To circumvent this, weakly-supervised video highlight detection (WSVHD) assumes the absence of frame-level annotations and mainly uses video-level labels. Leveraging breakthroughs in deep representation learning and Multiple Instance Learning (MIL)~\citep{xiong2019less, hong2020mini, li2024unsupervised}, WSVHD has achieved significant progress.

Recently, the emergence of multimodal large language models (MLLMs)~\citep{liu2023visual,wu2023multimodal,zhang2024vision} has revolutionized video understanding from signal-level perception to cognitive-level reasoning, with unprecedented semantic representational power enabled by large-scale training data and massive parameter scales. Various classical video understanding tasks have been reformulated as post-training of an MLLM~\citep{tang2025video}. Recent efforts have begun to explore adapting MLLMs for VHD, yet they still rely on fully-supervised paradigms~\citep{lee2025video}. This leaves a critical, underexplored question: \textit{How can we effectively post-train MLLMs for WSVHD?}

\begin{figure}[htbp]
	\centering
	\includegraphics[width=\linewidth, height=3cm, keepaspectratio]{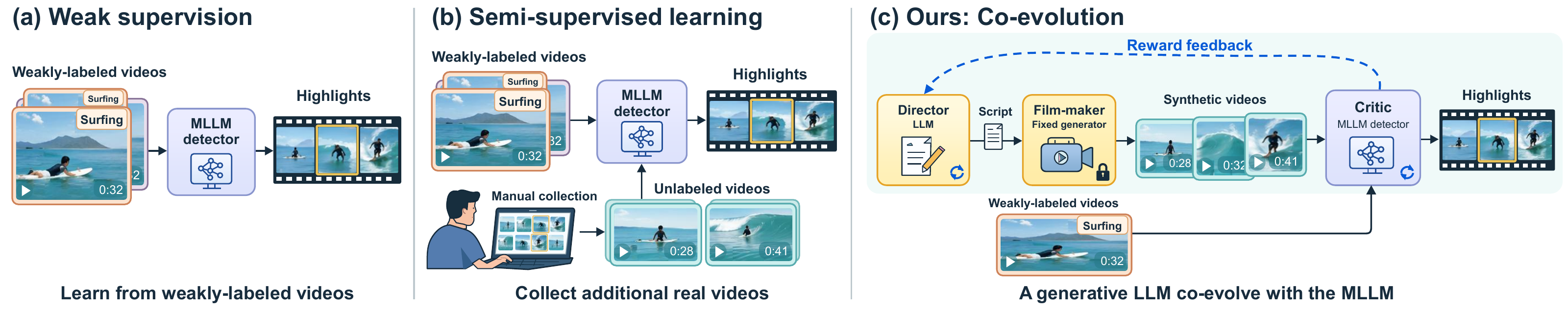}
	\caption{Diagrams of different post-training schemes for MLLM-based WSVHD: (a) fine-tuning an MLLM with weakly-labeled videos, (b) utilizing manually collected unlabeled data for semi-supervised learning, and (c) our generative co-evolution paradigm where two models interact and mutually improve.}
	\label{fig:teaser}
\end{figure}

In this work, we first apply off-the-shelf supervised fine-tuning (SFT) techniques for WSVHD, whose suboptimal results highlight the challenges of the low-data regime. We then propose a strong baseline that adapts an MLLM for WSVHD by utilizing MIL to train the task-specific adapter modules. Leveraging unlabeled video data available online, we take a further step by enhancing the MLLM's capabilities with semi-supervised learning (SSL). By incorporating the Mean Teacher~\citep{tarvainen2017mean} framework into training, we achieve additional improvements at the cost of slower model iteration due to the extra manual data collection stage.

To further mitigate this problem, we propose an innovative training framework featuring co-evolution of a discriminative MLLM and a paired generative LLM for WSVHD as shown in Fig.~\ref{fig:teaser}. Our approach removes the need for real unlabeled data collection for model regularization by integrating efficient video synthesis directly into the automated model-improvement loop. Rather than training the MLLM in isolation, we introduce an adversarial framework featuring a ``Director'' LLM equipped with a video generation tool. This Director synthesizes novel video content to regularize MLLM post-training while learning to generate topic-relevant, realistic highlights. By alternating between adapting the LLM and the MLLM, we strengthen the LLM for highlight generation and the MLLM for discrimination without manual data collection. Extensive experiments show that this co-evolution framework consistently outperforms standard SFT and classical SSL for WSVHD and achieves state-of-the-art results on public benchmarks.

Our main contributions are summarized as follows:

\begin{itemize}
	\item We systematically investigate the post-training of MLLMs dedicated to the challenging WSVHD problem.
	\item We propose a novel post-training scheme that leverages an opponent generative model to drive MLLM co-evolution with synthetic data, yielding substantial gains over traditional SFT and SSL baselines without manual data collection.
	\item Our proposed method achieves new state-of-the-art performance across three public benchmark datasets.
\end{itemize}

\section{Related Work}
\label{sec:related}

\noindent \textbf{Weakly-Supervised Video Highlight Detection.} Prior WSVHD studies focus on learning segment-level representations from video-level supervision using duration cues~\citep{xiong2019less}, contrastive learning~\citep{hong2020mini}, global context~\citep{ye2021temporal}, or cross-modal alignment and masked reconstruction~\citep{li2024unsupervised}. These pre-MLLM methods train small-scale models from scratch using raw audio-visual features in an isolated MIL process. In contrast, we leverage the rich vision-language knowledge in modern MLLMs and adapt them to this challenging task with a new training paradigm featuring a co-evolving video generation model.

\noindent \textbf{MLLMs for Video Understanding.} MLLMs have extended the capabilities of LLMs~\citep{touvron2023llama, wei2022chain} to non-textual modalities and have become increasingly popular in recent video understanding architectures~\citep{lin2024video}. While recent works like LLMVS~\citep{lee2025video} apply LLMs to fully-supervised VHD, our study provides an in-depth exploration of adapting MLLMs for the significantly more challenging weakly-supervised problem.

\noindent \textbf{Post-Training of MLLMs.} MLLMs are typically adapted to downstream tasks via SFT~\citep{ouyang2022training} or Reinforcement Learning from Human Feedback (RLHF)~\citep{rafailov2023direct}, often utilizing parameter-efficient techniques~\citep{hu2022lora}. Recently, Temp-R1~\citep{wu2026tempr1} and Time-R1~\citep{wang2026time} applied GRPO~\citep{shao2024deepseekmath} for video understanding. Building on this momentum, we propose a novel post-training framework tailored for WSVHD, which not only demonstrates superior performance over classical SFT, but also enjoys extra model regularization without manual data curation.

\noindent \textbf{Semi-Supervised Learning with Foundation Models.} Recent literature actively explores optimal strategies for utilizing unlabeled data to adapt highly parameterized foundation models~\citep{zhang2026revisiting}. Similarly, we strive to extract supplementary supervisory signals in low-data regimes. Uniquely, instead of maintaining a static repository of unlabeled videos, we integrate an automated video synthesis mechanism directly into the model adaptation loop. This mitigates the laborious manual curation, pre-processing overhead, and cross-topic label noise associated with static unlabeled datasets.

\noindent \textbf{Self-Improvement in Large Models.} To bypass expensive human annotations required by SFT and traditional RLHF, recent studies explore model self-evolution~\citep{pmlr-v235-yuan24d}. For instance, Vision-Zero~\citep{wang2026vision} enables MLLMs to iteratively improve through a multi-agent zero-sum game. Inspired by this, we propose a framework featuring the co-evolution of a generative LLM and a discriminative MLLM. This framework yields substantial model improvements with negligible human oversight, marking the first successful attempt at adapting an MLLM via automated model interaction for WSVHD.

\section{Methods}
\subsection{Problem Formulation}
Weakly-supervised video highlight detection aims to infer segment-level highlight scores with video-level annotations. A simplified analogy is predicting which key in a chain of keys opens a door when only knowing which keychains open the door. This abstraction originated in drug-activity prediction under the MIL framework~\citep{dietterich1997solving}, where bag-level supervision guides instance-level predictions.

Formally, we define a dataset of $N$ videos as $\sD = \{(\sV_i, y_i)\}_{i=1}^N$. Each video $\sV_i$ acts as a bag of $T_i$ temporal segments, represented by an instance feature matrix $\mV_i = [\vv_{i,1}, \vv_{i,2}, \dots, \vv_{i,T_i}] \in \R^{d \times T_i}$, where $\vv_{i,t} \in \R^d$ is the feature vector of the $t$-th segment. The scalar $y_i \in \{0, 1\}$ denotes the video-level label, indicating the presence ($y_i = 1$) or absence ($y_i = 0$) of highlight moments in the video. Our goal is to learn a scoring function $h: \R^{d \times T_i} \rightarrow [0, 1]^{T_i}$ that maps the video instance features to a temporal score vector $\vs_i = h(\mV_i) = [s_{i,1}, s_{i,2}, \dots, s_{i,T_i}]^\top \in [0, 1]^{T_i}$, without access to segment-level ground-truth labels. Here $s_{i,t} \in [0, 1]$ denotes the highlight score of the $t$-th segment.

\begin{figure}[htbp]
	\centering
	\includegraphics[width=\linewidth]{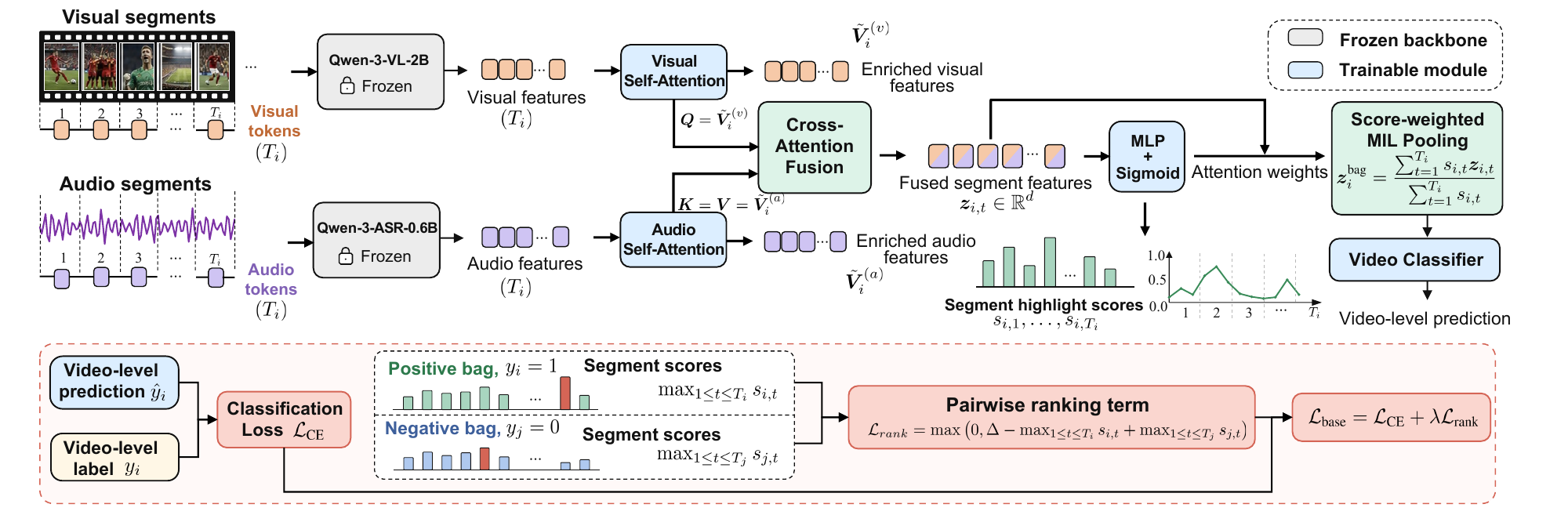}
	\caption{Diagram of the MIL baseline that extracts visual-audio features, followed by modality-specific self-attention and cross-attention fusion layers. A highlight prediction head outputs video-level and segment-level highlight scores, where a bag-level classification loss and a ranking loss are used for model supervision.}
	\label{fig:baseline}
\end{figure}

\subsection{A Baseline: Parameter-Efficient MLLM Adaptation with Multiple Instance Learning}
Our goal is to adapt an MLLM for segment-level highlight score prediction given only video-level supervision. We start by formulating WSVHD as a video question-answering problem: we fine-tune the MLLM using video-level prompts and answers, then prompt it to infer segment-level highlight scores at test time. This straightforward approach leverages mature off-the-shelf SFT techniques, as detailed in Appendix~\ref{app:sft}. However, we observe that vanilla SFT yields limited performance, likely due to the lack of clip-level supervision. This finding marks an early attempt at applying SFT to WSVHD and highlights the difficulty of adapting MLLMs under weak supervision.

To establish a stronger baseline for WSVHD, we adapt an MLLM within a MIL-guided framework as shown in Fig.~\ref{fig:baseline}. We freeze the MLLM backbone layers and add lightweight, learnable prediction modules. Given a video $\sV_i$ with $T_i$ temporal segments, we first extract unimodal visual and audio feature matrices $\mV^{(v)}_i \in \R^{d_v \times T_i}$ and $\mV^{(a)}_i \in \R^{d_a \times T_i}$ using pre-trained Qwen3 multimodal encoders~\citep{bai2025qwen3, shi2026qwen3}. To model temporal dependencies, these features are processed directly through modality-specific self-attention blocks, yielding $\tilde{\mV}^{(v)}_i = \text{SelfAttn}_v(\mV^{(v)}_i)$ and $\tilde{\mV}^{(a)}_i = \text{SelfAttn}_a(\mV^{(a)}_i)$. Before cross-modal fusion, the processed visual features $\tilde{\mV}^{(v)}_i$ are linearly projected to match the audio feature dimension $d = d_a$ (see Appendix~\ref{app:mil_baseline}). We then employ a multi-head cross-attention layer where queries are derived from the projected visual features and keys/values are derived from the audio features, producing the multimodal contextualized representation matrix $\mZ_i = [\vz_{i,1}, \vz_{i,2}, \dots, \vz_{i,T_i}] \in \R^{d \times T_i}$, where $\vz_{i,t} \in \R^d$ denotes the feature vector for the $t$-th segment.

These contextualized features are fed into a Multi-Layer Perceptron (MLP) with a sigmoid activation $\sigma(\cdot)$ to compute the instance-level highlight scores $s_{i,t} = \sigma(\text{MLP}_{\text{ins}}(\vz_{i,t})) \in [0, 1]$. Using $s_{i,t}$ as temporal attention weights, we aggregate the segment representations into a video-level bag feature vector $\vz_i^{\text{bag}} = \sum_{t=1}^{T_i} s_{i,t} \vz_{i,t} / \sum_{t=1}^{T_i} s_{i,t}$. A video-level classification head then outputs a two-class probability vector $\vp_i = \text{Softmax}(\text{MLP}_{\text{bag}}(\vz_i^{\text{bag}})) \in [0, 1]^2$, where $\hat{y}_i = p_i^{(1)}$ denotes the probability of video $\sV_i$ containing a highlight moment.

The model parameters are optimized end-to-end using a composite MIL loss~\citep{hong2020mini, li2024unsupervised}. During training, positive and negative bags (sets of video segments) are sampled from videos with positive and negative labels, respectively. First, bag-level classification is enforced via a binary cross-entropy loss over a mini-batch $\sB$, defined as
\begin{equation}
	\label{eq:ce}
	\mathcal{L}_{\text{CE}} = - \frac{1}{|\sB|} \sum_{i \in \sB} \log p_i^{(y_i)}.
\end{equation}
Secondly, a pairwise ranking loss is applied between positive bags $\sB^+ = \{i \in \sB \mid y_i = 1\}$ and negative bags $\sB^- = \{j \in \sB \mid y_j = 0\}$. Letting $s_i^{\max} = \max_t s_{i,t}$ and $[x]_+ = \max(0, x)$, this auxiliary loss ensures that the peak score of a positive bag exceeds that of a negative bag by at least a margin $\Delta$:
\begin{equation}
	\label{eq:rank}
	\mathcal{L}_{\text{rank}} = \frac{1}{|\sB^+| |\sB^-|} \sum_{i \in \sB^+,\, j \in \sB^-} \bigl[\Delta - s_i^{\max} + s_j^{\max}\bigr]_+.
\end{equation}
The overall baseline training objective is $\mathcal{L}_{\text{base}} = \mathcal{L}_{\text{CE}} + \lambda \mathcal{L}_{\text{rank}}$, where $\lambda$ is a balancing hyperparameter.

\subsection{Regularized Highlight Score Prediction Using Unlabeled Videos}
\label{sec:mean_teacher}
To mitigate the supervision scarcity in our baseline, we incorporate a semi-supervised Mean Teacher framework~\citep{tarvainen2017mean} leveraging curated unlabeled videos. The architecture consists of an active student model (parameters $\vtheta^{S}$) and a structurally identical teacher model (parameters $\vtheta^{T}$). The teacher is updated via an exponential moving average (EMA) of the student at each training step: $\vtheta^{T} \leftarrow \gamma \vtheta^{T} + (1 - \gamma) \vtheta^{S}$, where $\gamma \in [0, 1)$ is the momentum hyperparameter.

For a mini-batch of unlabeled videos $\sB_u$, we enforce prediction consistency between the networks. Given a video $\sV_i \in \sB_u$, let $\vs_i^{S} \in [0, 1]^{T_i}$ and $\hat{y}_i^{S} \in [0, 1]$ represent the student's instance-level temporal score vector and bag-level highlight probability, while $\vs_i^{T}$ and $\hat{y}_i^{T}$ denote the teacher's corresponding outputs. We align the segment-level predictions using Mean Squared Error (MSE) and the global bag-level probability distributions using Kullback--Leibler (KL) divergence. Defining the binary bag-level probability vectors as $\vp_i^{S} = [1 - \hat{y}_i^{S}, \hat{y}_i^{S}]^\top$ and $\vp_i^{T} = [1 - \hat{y}_i^{T}, \hat{y}_i^{T}]^\top$, the overall consistency loss is formulated as
\begin{equation}
	\label{eq:mt}
	\mathcal{L}_{\text{MT}} = \frac{1}{|\sB_u|} \sum_{i \in \sB_u} \left( \frac{1}{T_i} \|\vs_i^{S} - \vs_i^{T}\|^2 + \beta\,\KL\!\left(\vp_i^{T} \Vert \vp_i^{S}\right) \right),
\end{equation}
where $\beta$ balances the bag-level alignment. This regularization encourages stable predictions on unseen data and is directly added to the baseline objective $\mathcal{L}_{\text{base}}$.

\begin{figure}[htbp]
	\centering
	\includegraphics[width=\linewidth]{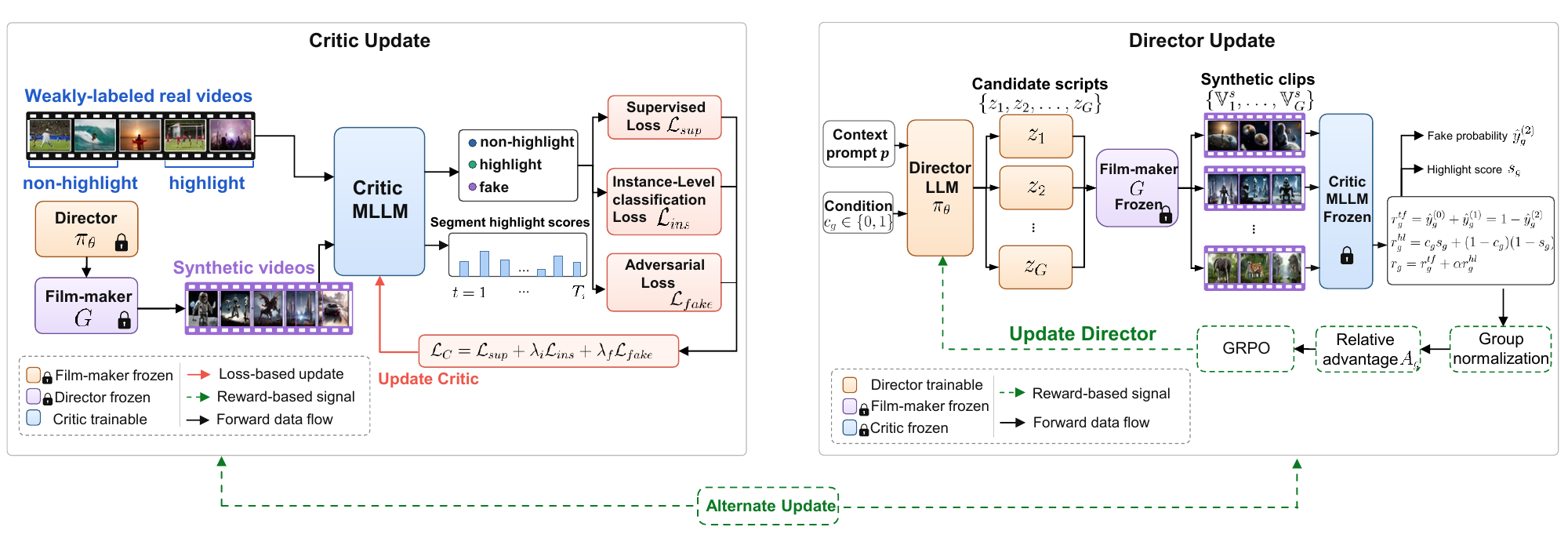}
	\caption{The proposed generative co-evolution post-training paradigm. The Critic updates using weakly-labeled real videos and synthetic videos generated by the Director. The Director updates via GRPO using the Critic's rewards.}
	\label{fig:coevolution}
\end{figure}

\subsection{Toward Automated Model Iteration via Generative Co-Evolution}
\label{sec:co-evolution}
The previous semi-supervised learning attempt improves model performance without extra frame-level annotations for WSVHD. However, collecting additional real videos faces several fundamental bottlenecks:

\noindent\emph{Requirement for manual data curation:} Manual search, quality assurance, and pre-processing of extra unlabeled data are prohibitively time-consuming and stall rapid model iteration.

\noindent\emph{Inflexibility to varying highlight topics:} A static repository of unlabeled videos struggles to scale to the dynamic, ever-changing highlight topics that emerge in user-generated content communities.

\noindent\emph{Vulnerability to dataset bias and label noise:} Real-world data harbors inherent biases that induce shortcut learning. In addition, a single video often contains content corresponding to multiple topics, which manual curation frequently overlooks. Consequently, during topic-specific MIL, presumed negative videos may inadvertently contain positive instances, introducing severe label noise that hinders training.

Instead of laboriously hunting for domain-specific videos, we ask: \emph{can we automatically synthesize the targeted video data we need?} Using a static video generator is tempting, yet recent breakthroughs in model self-evolution~\citep{wang2026vision} suggest a paradigm shift that inspires a broader perspective. Unlike SFT bounded by fixed datasets or traditional RLHF relying on static environmental rewards, enhanced model capabilities can emerge through direct interactions among models. Motivated by this trend, alongside recent progress in text-to-video generation~\citep{wan2025wan,zhang2025turbodiffusion}, we further ask: \emph{can we move beyond a static tool and drive the generator to self-improve through deep synergy with our existing MIL framework?} We address this question by proposing a \emph{generative co-evolution} training paradigm as shown in Fig.~\ref{fig:coevolution}.

Our framework comprises three components: a \textit{Director} (an LLM), a \textit{Film-maker} (a text-to-video synthesis tool), and a \textit{Critic} (the target MLLM optimizing for WSVHD). The Director, parameterized by vector $\vtheta$ and denoted as $\pi_{\vtheta}(z \mid p)$, receives a context prompt $p$ and auto-regressively generates a detailed scene script $z$. The Film-maker, $\mathcal{G}(z)$, renders this script into a synthetic video clip. By sampling various prompts, we construct a pool of synthetic video clips, $\sD_s = \{(u^s_k, c_k)\}_{k=1}^K$, where $c_k \in \{0, 1\}$ serves as the conditional generation prompt label (highlight or non-highlight). Rather than using a static data generator, we alternate the optimization of the Director and the adaptation of the Critic so that both models mutually improve. Our training design builds upon the principles of semi-supervised GANs for image classification~\citep{dai2017good}, while introducing fundamental differences tailored to WSVHD.

\noindent\textbf{Director Update.} In semi-supervised GANs, the image generator is optimized end-to-end via gradients from the discriminator. However, because discrete script generation and text-to-video rendering are non-differentiable, we optimize the Director $\pi_{\vtheta}$ using Group Relative Policy Optimization (GRPO) while freezing the Critic's parameters. At each iteration, we sample a single binary target condition $c_p \in \{0, 1\}$ and select the corresponding prompt $p$ (either the positive highlight template or the negative non-highlight template; see Appendix~\ref{app:implementation_details}). Conditioned on $p$, the Director generates a group of $G$ candidate scripts $\{z_1, z_2, \dots, z_G\}$, which the Film-maker renders into synthetic clips $\{u^s_1, \dots, u^s_G\}$.

\noindent\textbf{Bag-Level True-Fake Reward.} Inspired by the discriminator objective in semi-supervised GANs~\citep{dai2017good}, we expand the Critic's video-level head to three classes, $c \in \{0, 1, 2\}$, denoting \textit{non-highlight}, \textit{highlight}, and \textit{fake}, respectively, to encourage realistic synthesis. Each candidate clip is augmented into a video bag (see Appendix~\ref{app:implementation_details}) and fed to the frozen Critic; taking only the resulting bag-level probability vector $\hat{\vy}_g$, we compute the realism reward $r^{tf}_g = \hat{y}^{(0)}_g + \hat{y}^{(1)}_g = 1 - \hat{y}^{(2)}_g$, i.e., the likelihood that the synthetic bag is recognized by the Critic as non-fake.

\noindent\textbf{Instance-Level Highlight Reward.} Semi-supervised GANs~\citep{dai2017good} rely solely on a realism objective. In contrast, we explicitly push the Director to generate prototypical highlight and non-highlight clips to strengthen the supervisory signal beyond realism. To obtain segment-level scores across the group, all $G$ candidate clips are concatenated into a single sequence and passed through the frozen Critic, yielding instance-level highlight scores $\{s_1, \dots, s_G\}$. Using the shared group condition $c_p \in \{0, 1\}$—where $c_p = 1$ targets a highlight moment and $c_p = 0$ targets non-highlight background context—we define the instance-level reward as $r^{hl}_g = c_p s_g + (1 - c_p)(1 - s_g)$.

The total reward for the $g$-th clip linearly combines realism and semantic accuracy as $r_g = r^{tf}_g + \alpha r^{hl}_g$. We normalize these rewards within the group to calculate the relative advantage $A_g = (r_g - \mu_r) / \sigma_r$, where $\mu_r$ and $\sigma_r$ are the group mean and standard deviation. The Director is updated by maximizing the standard GRPO surrogate objective:
\begin{equation}
	\label{eq:grpo}
	\mathcal{J}_{D}(\vtheta) = \E_{p, \{z_g\}_{g=1}^G} \left[ \frac{1}{G} \sum_{g=1}^G \min \big( \rho_g(\vtheta) A_g,\, \text{clip}(\rho_g(\vtheta), 1-\epsilon, 1+\epsilon) A_g \big) \right],
\end{equation}
where $\rho_g(\vtheta) = \pi_{\vtheta}(z_g \mid p) / \pi_{\vtheta_{\text{old}}}(z_g \mid p)$.

\noindent\textbf{Critic Update.} During its optimization phase, the Critic abandons unlabeled real data and processes two parallel data streams: real weakly-labeled bags from $\sD = \{(\sV_i, y_i)\}_{i=1}^N$ and synthetic bags constructed by sampling clips from the clip pool $\sD_s$. For an input video, the Critic extracts the aggregated bag-level feature vector $\vz^{\text{bag}}$ and applies the three-class head $\text{MLP}_{\text{vid}}$ (replacing the binary $\text{MLP}_{\text{bag}}$ head) to output $\hat{\vy} = \text{Softmax}(\text{MLP}_{\text{vid}}(\vz^{\text{bag}})) \in [0, 1]^3$. Each synthetic bag $(\sV^s_m, \vc_m)$ is formed by sampling $T_m \in [10, 50]$ clips from $\sD_s$, with condition vector $\vc_m = [c_{m,1}, \dots, c_{m,T_m}]^\top \in \{0, 1\}^{T_m}$. The Critic simultaneously optimizes the supervised loss for WSVHD and additional losses from the synthetic bags via the following three-part objective:
\begin{enumerate}
	\item \textbf{Supervised Loss:} Replaces the binary cross-entropy term in $\mathcal{L}_{\text{base}}$ with a three-class cross-entropy loss over the real weakly-labeled bags $\sB$—assigning target class $0$ to real negative bags ($y_i = 0$) and target class $1$ to real positive bags ($y_i = 1$)—while keeping the pairwise ranking loss unchanged:
	\begin{equation}
		\label{eq:sup}
		\mathcal{L}_{\text{sup}} = - \frac{1}{|\sB|} \sum_{i \in \sB} \log \hat{y}_i^{(y_i)} + \lambda \mathcal{L}_{\text{rank}}.
	\end{equation}
	\item \textbf{Adversarial Loss:} Assigns target class $2$ (fake) exclusively to synthetic bags sampled from $\sD_s$, computed as
	\begin{equation}
		\label{eq:fake}
		\mathcal{L}_{\text{fake}} = - \E_{(\sV^s_m, \vc_m)} \bigl[ \log \hat{y}^{(2)}_m \bigr].
	\end{equation}
	\item \textbf{Instance-Level Classification Loss:} Leverages the prompt condition sequence $\vc_m$ of each sampled synthetic bag as segment-level pseudo-labels for the instance scores $s_{m,t}$, formulated as
	\begin{equation}
		\label{eq:ins}
		\mathcal{L}_{\text{ins}} = - \E_{(\sV^s_m, \vc_m)} \bigg[ \frac{1}{T_m} \sum_{t=1}^{T_m} \bigl( c_{m,t} \log s_{m,t} + (1 - c_{m,t}) \log (1 - s_{m,t}) \bigr) \bigg].
	\end{equation}
\end{enumerate}
The composite Critic loss is minimized as $\mathcal{L}_{C} = \mathcal{L}_{\text{sup}} + \lambda_f \mathcal{L}_{\text{fake}} + \lambda_{i} \mathcal{L}_{\text{ins}}$, governed by balancing hyperparameters $\lambda_f$ and $\lambda_{i}$. Specifically, to construct balanced mini-batches across the real and synthetic streams, one synthetic bag is sampled for every real training bag, ensuring identical batch sizes for both sources. Each synthetic bag comprises $10$ to $50$ randomly sampled generated clips, maintaining a fixed $20\%$ ratio of positive highlight clips. We use $\lambda_f=\lambda_i=1$ in the experiments. We alternately update the Director and the Critic; the full procedure is summarized in Algorithm~\ref{alg:coevolution} (Appendix~\ref{app:algorithm}).

In summary, our generative co-evolution framework shares the adversarial spirit of semi-supervised Generative Adversarial Networks (GANs)~\citep{dai2017good} yet differs in two key respects. First, because discrete script generation and text-to-video rendering are non-differentiable, we formulate the interaction as a reinforcement learning problem driven by scalar rewards from the Critic. Second, we introduce an instance-level reward and classification loss to enhance highlight video generation and provide fine-grained supervision for the Critic. Overall, our framework inherits the advantages of semi-supervised GANs for image classification while introducing tailored components that address the specific characteristics of WSVHD. During inference, the Director, Film-maker, and $\text{MLP}_{\text{vid}}$ head are discarded, incurring zero additional overhead over the MIL baseline.

\section{Experiments}
We conduct comprehensive ablation studies to validate each component of our generative co-evolution framework and benchmark it against state-of-the-art methods across three public datasets. Implementation details and extended results are provided in the appendix.

\subsection{Benchmarks and Evaluation Metrics}
We evaluate our method on three benchmarks spanning diverse highlight domains: TVSum~\citep{song2015tvsum}, YouTube Highlights~\citep{sun2014ranking}, and MoSu~\citep{kim2026triplesumm}. The former two are established WSVHD benchmarks extensively used in prior work, and the recent MoSu dataset offers a significantly larger-scale evaluation.

\noindent\textbf{TVSum} contains 50 videos across 10 distinct topics. Following standard protocols~\citep{cai2018weakly,xiong2019less}, we evaluate Top-5 mAP using the toolkit from~\cite{hong2020mini}, defining the top-scoring $50\%$ of human-annotated shots as ground-truth highlights.

\noindent\textbf{YouTube Highlights} spans six domains: dogs, gymnastics, parkour, skating, skiing, and surfing, with segment-level binary highlight annotations. We follow the splits from~\cite{liu2022umt} and compute mAP using the tools from~\cite{hong2020mini}.

\noindent\textbf{MoSu} (Most Replayed Multimodal Video Summarization) is a large-scale benchmark comprising 52,678 videos ($\sim$4,000 hours) clustered into 10 coarse categories, with ground-truth scores derived from viewer replay behavior and evaluated via mAP50. To verify that our training framework is not limited to a specific feature encoder, we directly utilize the official pre-extracted features provided by the authors. Because MoSu already contains over 52k videos, manually curating a small set of extra unlabeled videos for Mean Teacher SSL yields negligible regularization benefit; we therefore evaluate the MIL baseline and generative co-evolution variants directly.

\begin{table}[htbp]
	\centering
	\caption{Summary of ablation studies on the TVSum dataset. \textbf{R.U.D.} denotes real unlabeled data, \textbf{Synth.} denotes synthetic data, \textbf{Clips} denotes the number of synthetic clips, \textbf{Rew.} denotes reward type (Bag = bag-only, Full = full reward), and \textbf{Dir. Up.} denotes director update. V and V+A denote visual-only and audio-visual inputs, respectively. Averages are computed from unrounded per-domain scores (see Tables~\ref{tab:extended_ablation} and~\ref{tab:rounds_iterations_comparison}). The SFT experiments, including the baseline and the variant trained with segment-level pseudo-labels from our final co-evolved Critic, are described in Appendix~\ref{app:sft}.}
	\label{tab:ablation}
	\resizebox{0.92\textwidth}{!}{%
		\begin{tabular}{lcccccc}
			\toprule
			Method & R.U.D. & Synth. & Clips & Rew. & Dir. Up. & Average Top-5 mAP \\
			\midrule
			\multicolumn{7}{l}{\textit{Training Paradigm}} \\
			SFT (Qwen3-VL-2B, V) & $-$ & $-$ & $-$ & $-$ & $-$ & 0.729 \\
			SFT (Qwen2.5-Omni-3B, V+A) & $-$ & $-$ & $-$ & $-$ & $-$ & 0.693 \\
			SFT (Critic pseudo-labels, V) & $-$ & $-$ & $-$ & $-$ & $-$ & 0.744 \\
			MLLM + MIL & $-$ & $-$ & $-$ & $-$ & $-$ & 0.768 \\
			MLLM + MIL + SSL & $\checkmark$ & $-$ & $-$ & $-$ & $-$ & 0.773 \\
			\midrule
			\multicolumn{7}{l}{\textit{Director Update \& Reward}} \\
			Ours (no director update) & $-$ & $\checkmark$ & 100 & $-$ & $\xmark$ & 0.778 \\
			Ours (Bag-only Reward) & $-$ & $\checkmark$ & 100 & Bag & $\checkmark$ & 0.782 \\
			\midrule
			\multicolumn{7}{l}{\textit{Number of Synthetic Clips ($R=1$, 100 steps)}} \\
			Ours (Full, 100 clips) & $-$ & $\checkmark$ & 100 & Full & $\checkmark$ & 0.800 \\
			Ours (Full, 300 clips) & $-$ & $\checkmark$ & 300 & Full & $\checkmark$ & 0.802 \\
			Ours (Full, 500 clips) & $-$ & $\checkmark$ & 500 & Full & $\checkmark$ & 0.788 \\
			\midrule
			\multicolumn{7}{l}{\textit{Training Rounds \& GRPO Steps (100 clips)}} \\
			Ours ($R=1$, 300 steps) & $-$ & $\checkmark$ & 100 & Full & $\checkmark$ & 0.803 \\
			Ours ($R=2$, 100 steps) & $-$ & $\checkmark$ & 100 & Full & $\checkmark$ & 0.795 \\
			\bottomrule
		\end{tabular}%
	}
\end{table}

\subsection{Ablation Study}
Table~\ref{tab:ablation} ablates our training paradigm and design choices on TVSum.

\noindent\textbf{MIL Adaptation Improves Over Vanilla SFT.} Vanilla video-level SFT underperforms due to weak supervision scarcity ($0.729$ V / $0.693$ V+A), whereas MIL adaptation raises Top-5 mAP to $0.768$. This indicates that the MIL baseline, which introduces ranking regularization via an explicit MIL objective to train lightweight adapters, is far better suited to WSVHD.

\noindent\textbf{Extra Semi-Supervised Regularization Is Effective.} Compared with the MIL baseline, adding Mean Teacher with curated unlabeled videos yields a further gain to $0.773$. This confirms that WSVHD performance is constrained by a small fixed pool of weakly-labeled videos, and that supplementary signals from unlabeled videos help regularize training.

\noindent\textbf{Introducing Synthetic Videos Is Effective.} To isolate the impact of synthetic data, we use a static frozen Director (Ours without director update) with the Film-maker to produce synthetic clips for Phase~3 of Algorithm~\ref{alg:coevolution}. With just 100 clips, this achieves $0.778$ Top-5 mAP—on par with SSL using curated real unlabeled videos. Remarkably, this demonstrates for the first time how a video generation tool can enhance WSVHD without real unlabeled data, providing strong supervisory signals while eliminating manual curation bottlenecks.

\noindent\textbf{Generative Co-Evolution Further Improves Performance.} Compared with using a static Director ($0.778$), our generative co-evolution framework further improves performance, reaching an average Top-5 mAP of $0.800$ (100 clips) and $0.802$ (300 clips). This indicates that co-evolution drives the Director to generate highlight-aware training data that substantially strengthens the Critic.

\begin{figure}[tbh]
	\centering
	\includegraphics[width=\linewidth]{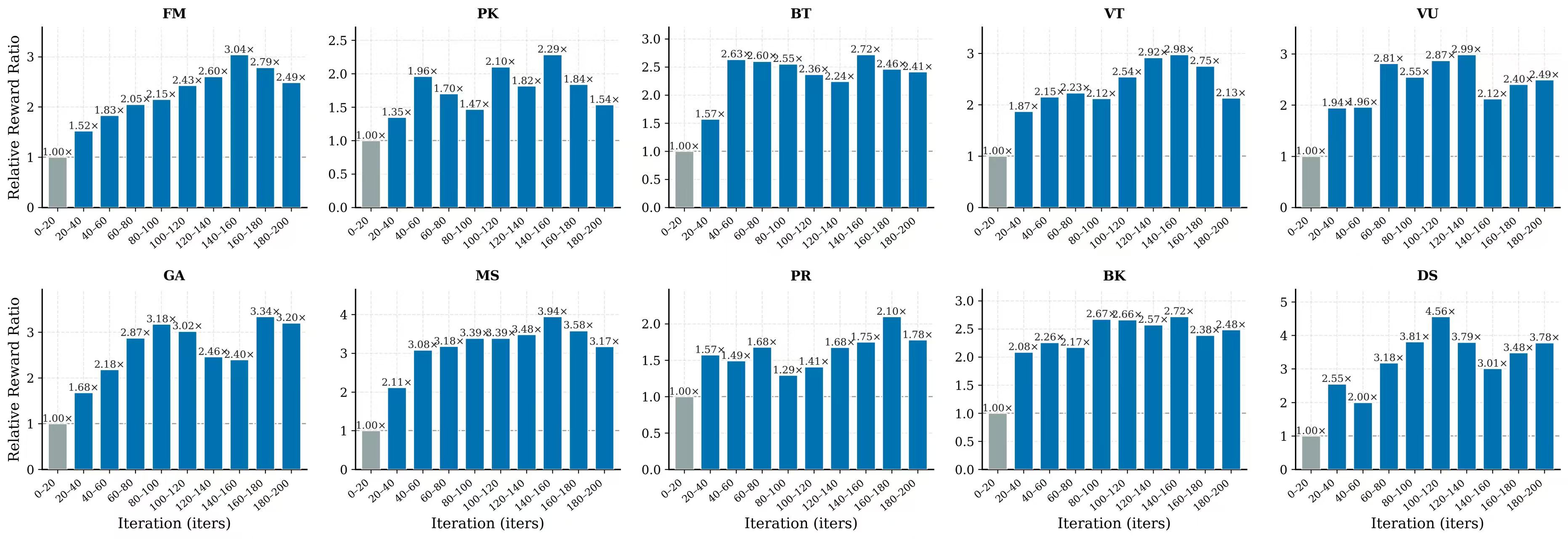}
	\caption{Trend of instance-level highlight rewards evaluated by an independent, frozen critic trained without generative co-evolution (MLLM + MIL + SSL) across TVSum topics. Training spans two rounds of 100 GRPO iterations each, synthesizing 16 video clips per sampling iteration and grouping every 80 clips into a bag for critic inference. Rewards for positive synthetic clips are smoothed and averaged every 20 iterations, then normalized by the initial 20-iteration average to illustrate relative salience gains over time.}
	\label{fig:grpo_relative_reward}
\end{figure}

To independently verify that the Director learns to synthesize better highlight moments, we evaluate positive synthetic clips using a frozen external critic (MLLM + MIL + SSL) trained without co-evolution. This critic already exhibits strong discriminative capability (Table~\ref{tab:ablation}) and serves as a fair judge. As shown in Fig.~\ref{fig:grpo_relative_reward}, relative highlight rewards increase several-fold across all TVSum topics, confirming that the Director synthesizes clips with markedly higher highlight salience. Extending GRPO to 300 steps yields only a marginal gain ($0.803$), whereas a second round ($R=2$) slightly declines to $0.795$ due to diversity saturation in lightweight video generators. We therefore adopt $R=1$ (100 steps) as the default trade-off.

\begin{figure}[tbh]
	\centering
	\includegraphics[width=\linewidth]{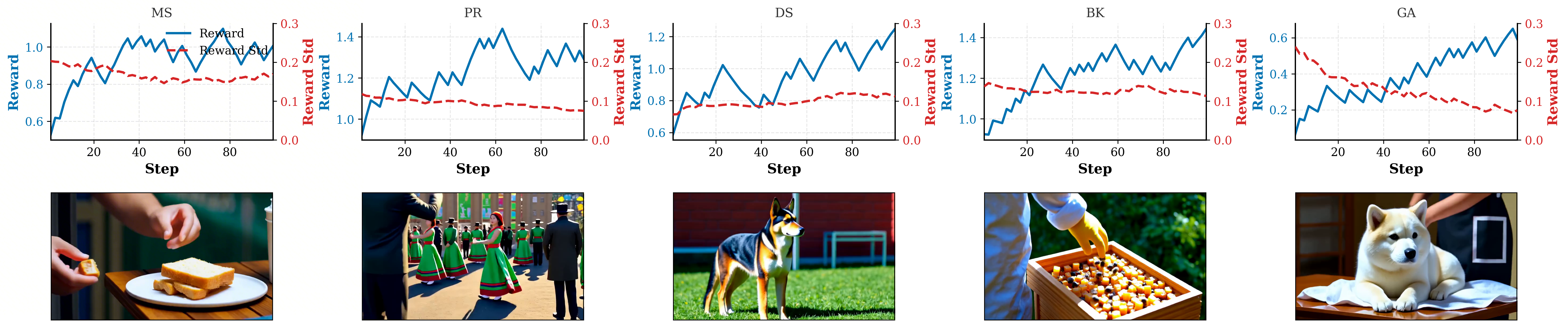}
	\caption{Visualization of the Director rewards and synthetic videos during the training process on the TVSum dataset for topics MS, PR, DS, BK, and GA.}
	\label{fig:director_dynamics}
\end{figure}

\noindent\textbf{Efficacy of the Reward Formulation.} Compared with updating the Director via GRPO using only the bag-level realism reward ($0.782$), incorporating the instance-level highlight reward further boosts Top-5 mAP to $0.800$. This validates our composite reward design, forcing the Director to capture fine-grained highlight semantics rather than aiming solely for video realism. Fig.~\ref{fig:director_dynamics} qualitatively illustrates steady reward growth and semantically aligned synthetic frames during GRPO training.

\noindent\textbf{Synthetic Clip Pool Size.} Varying $K \in \{100, 300, 500\}$ shows that $K = 300$ achieves the peak Top-5 mAP ($0.802$), balancing synthetic augmentation against real-data dominance.

\noindent\textbf{Improving the SFT Baseline with Critic Pseudo-Labels.} Although ground-truth segment-level labels are unavailable for SFT, training the visual-only SFT baseline with segment-level pseudo-labels generated by our final co-evolved Critic improves performance from $0.729$ to $0.744$ on TVSum and from $0.579$ to $0.630$ on YouTube Highlights (see Appendix~\ref{app:sft}). These gains show that our framework produces reliable, highlight-aware segment predictions from video-level labels alone, offering a promising direction for future SFT-based WSVHD methods.

\begin{table}[ht]
	\centering
	\caption{Top-5 mAP on the TVSum dataset. Best and second-best results in the Average column are \textbf{boldfaced} and \underline{underlined}, respectively (the same convention applies to the following tables).}
	\label{tab:comp_tvsum}
	\resizebox{\textwidth}{!}{%
		\begin{tabular}{lccccccccccc}
			\toprule
			Method & VT & VU & GA & MS & PK & PR & FM & BK & BT & DS & Average \\
			\midrule
			KVS~\citep{potapov2014category}      & 0.353 & 0.441 & 0.402 & 0.417 & 0.382 & 0.403 & 0.397 & 0.342 & 0.419 & 0.394 & 0.398 \\
			DPP~\citep{gong2014diverse}      & 0.399 & 0.453 & 0.457 & 0.462 & 0.437 & 0.446 & 0.442 & 0.395 & 0.464 & 0.449 & 0.447 \\
			sLSTM~\citep{zhang2016video}    & 0.411 & 0.462 & 0.463 & 0.477 & 0.448 & 0.461 & 0.452 & 0.406 & 0.471 & 0.455 & 0.451 \\
			SM~\citep{gygli2015video}       & 0.415 & 0.467 & 0.469 & 0.478 & 0.445 & 0.458 & 0.451 & 0.407 & 0.473 & 0.453 & 0.461 \\
			SMRS~\citep{elhamifar2012see}     & 0.272 & 0.324 & 0.331 & 0.362 & 0.289 & 0.276 & 0.302 & 0.297 & 0.314 & 0.295 & 0.306 \\
			Quasi~\citep{kim2014joint}    & 0.336 & 0.369 & 0.342 & 0.375 & 0.324 & 0.301 & 0.318 & 0.295 & 0.327 & 0.309 & 0.329 \\
			MBF~\citep{chu2015video}      & 0.295 & 0.357 & 0.325 & 0.412 & 0.318 & 0.334 & 0.365 & 0.313 & 0.365 & 0.357 & 0.345 \\
			CVS~\citep{panda2017collaborative}      & 0.328 & 0.413 & 0.379 & 0.398 & 0.354 & 0.381 & 0.365 & 0.326 & 0.402 & 0.378 & 0.372 \\
			SG~\citep{mahasseni2017unsupervised}       & 0.423 & 0.472 & 0.475 & 0.489 & 0.456 & 0.473 & 0.464 & 0.417 & 0.483 & 0.466 & 0.462 \\
			VESD~\citep{cai2018weakly}     & 0.447 & 0.493 & 0.496 & 0.503 & 0.478 & 0.485 & 0.487 & 0.441 & 0.492 & 0.488 & 0.481 \\
			DSN~\citep{panda2017weakly}      & 0.373 & 0.441 & 0.428 & 0.436 & 0.411 & 0.417 & 0.412 & 0.368 & 0.435 & 0.416 & 0.424 \\
			LM~\citep{xiong2019less}       & 0.559 & 0.429 & 0.612 & 0.540 & 0.604 & 0.475 & 0.432 & 0.663 & 0.691 & 0.626 & 0.563 \\
			MINI-Net~\citep{hong2020mini} & 0.785 & 0.566 & 0.736 & 0.753 & 0.769 & 0.633 & 0.612 & 0.756 & 0.756 & 0.656 & 0.702 \\
			LR~\citep{ye2021temporal}       & 0.850 & 0.714 & 0.819 & 0.786 & 0.802 & 0.755 & 0.716 & 0.773 & 0.786 & 0.681 & 0.768 \\
			CHD~\citep{badamdorj2022contrastive}      & -- & -- & -- & -- & -- & -- & -- & -- & -- & -- & 0.528 \\
			RASL~\citep{li2024unsupervised} & 0.897 & 0.657 & 0.925 & 0.583 & 0.847 & 0.830 & 0.697 & 0.833 & 0.875 & 0.890 & \underline{0.783} \\
			\midrule
			Ours     & 0.824 & 0.741 & 0.872 & 0.788 & 0.806 & 0.725 & 0.758 & 0.837 & 0.880 & 0.787 & \textbf{0.802} \\
			\bottomrule
		\end{tabular}%
	}
\end{table}

\begin{table}[ht]
	\centering
	\caption{mAP on the YouTube Highlights dataset. Averages for our methods are computed from unrounded per-domain scores.}
	\label{tab:comp_youtube}
	\resizebox{\textwidth}{!}{%
		\begin{tabular}{lccccccc}
			\toprule
			Method & Dog & Gymnastics & Parkour & Skating & Skiing & Surfing & Average \\
			\midrule
			GIF~\citep{gygli2016video2gif}     & 0.308 & 0.335 & 0.540 & 0.554 & 0.328 & 0.541 & 0.464 \\
			LSVM~\citep{sun2014ranking}     & 0.60  & 0.41  & 0.61  & 0.62  & 0.36  & 0.51  & 0.54  \\
			RARE~\citep{yang2015unsupervised}     & 0.49  & 0.35  & 0.50  & 0.25  & 0.22  & 0.49  & 0.38  \\
			LM~\citep{xiong2019less}       & 0.579 & 0.417 & 0.670 & 0.578 & 0.486 & 0.651 & 0.564 \\
			MINI-Net~\citep{hong2020mini} & 0.577 & 0.574 & 0.698 & 0.522 & 0.539 & 0.593 & 0.584 \\
			LR~\citep{ye2021temporal}       & 0.554 & 0.623 & 0.701 & 0.691 & 0.601 & 0.598 & 0.630 \\
			CHD~\citep{badamdorj2022contrastive}      & 0.606 & 0.711 & 0.742 & 0.498 & 0.682 & 0.685 & \underline{0.654} \\
			RASL~\citep{li2024unsupervised}     & 0.642 & 0.758 & 0.709 & 0.456 & 0.665 & 0.667 & 0.651 \\
			\midrule
			Ours (MLLM + MIL) & 0.638 & 0.586 & 0.764 & 0.545 & 0.575 & 0.649 & 0.626 \\
			Ours (MLLM + MIL + SSL) & 0.643 & 0.595 & 0.775 & 0.556 & 0.590 & 0.653 & 0.635 \\
			Ours (no director update) & 0.647 & 0.601 & 0.808 & 0.575 & 0.601 & 0.664 & 0.649 \\
			Ours & 0.679 & 0.628 & 0.819 & 0.587 & 0.613 & 0.698 & \textbf{0.670} \\
			\bottomrule
		\end{tabular}%
	}
\end{table}

\begin{table}[ht]
	\centering
	\caption{mAP50 on the MoSu dataset using the official pre-extracted audio-visual features. \textbf{T.} denotes Topic. Averages are computed from unrounded per-domain scores.}
	\label{tab:mosu_topics}
	\resizebox{\textwidth}{!}{%
		\begin{tabular}{lccccccccccc}
			\toprule
			Method & T.1 & T.2 & T.3 & T.4 & T.5 & T.6 & T.7 & T.8 & T.9 & T.10 & Average \\
			\midrule
			MINI-Net~\citep{hong2020mini} & 0.599 & 0.558 & 0.596 & 0.587 & 0.626 & 0.584 & 0.593 & 0.587 & 0.613 & 0.579 & 0.592 \\
			DL-VHD~\citep{Xu_2021_ICCV} & 0.592 & 0.565 & 0.591 & 0.597 & 0.635 & 0.577 & 0.590 & 0.586 & 0.607 & 0.576 & 0.592 \\
			\midrule
			Ours (MIL Baseline) & 0.575 & 0.554 & 0.594 & 0.588 & 0.641 & 0.567 & 0.582 & 0.590 & 0.617 & 0.580 & 0.589 \\
			Ours (no director update) & 0.593 & 0.566 & 0.599 & 0.603 & 0.654 & 0.571 & 0.596 & 0.582 & 0.612 & 0.576 & \underline{0.595} \\
			Ours & 0.606 & 0.565 & 0.601 & 0.616 & 0.682 & 0.576 & 0.594 & 0.593 & 0.614 & 0.600 & \textbf{0.605} \\
			\bottomrule
		\end{tabular}%
	}
\end{table}

\subsection{Comparison with State-of-the-Art Approaches}
We compare our framework against a comprehensive range of classical and recent video highlight detection and summarization methods spanning fully and weakly supervised paradigms. As shown in Tables~\ref{tab:comp_tvsum}, \ref{tab:comp_youtube}, and~\ref{tab:mosu_topics}, our method establishes new state-of-the-art results across TVSum\footnote{For RASL~\citep{li2024unsupervised}, Table~\ref{tab:comp_tvsum} reports the mean Top-5 mAP ($0.783$) as published in the original paper, where it appears consistently across four tables (Tables~II--V). Although the per-topic scores reported once in that paper average to $0.803$, direct correspondence with the original authors indicated that $0.783$ is the intended mean.}, YouTube Highlights, and MoSu.

On the classic benchmarks (Tables~\ref{tab:comp_tvsum} and~\ref{tab:comp_youtube}), our approach achieves average mAP scores of \textbf{0.802} and \textbf{0.670}, respectively, outperforming all existing methods. Unlike earlier approaches that train small-scale models from scratch on isolated audio-visual features, our Critic leverages rich multimodal representations from pre-trained MLLM encoders and overcomes stationary weakly-labeled dataset bottlenecks through generative co-evolution.

\begin{figure}[htbp]
	\centering
	\includegraphics[width=\linewidth]{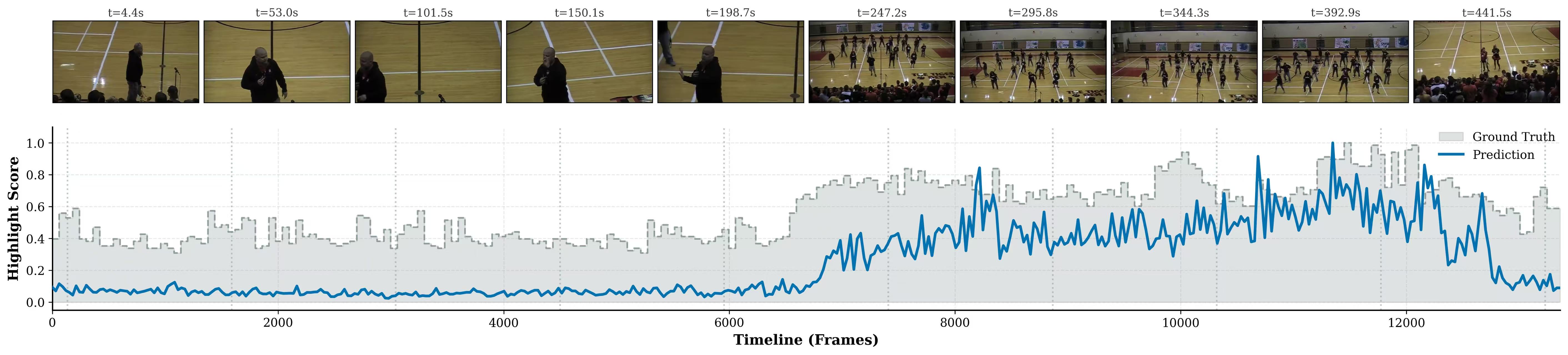}
	\caption{Highlight score predictions on the TVSum dataset for the flash mob topic. Additional qualitative curves across TVSum and YouTube Highlights are provided in Appendix~\ref{app:highlight_prediction}.}
	\label{fig:qualitative_results}
\end{figure}

On the large-scale MoSu dataset (Table~\ref{tab:mosu_topics}), our method achieves a leading average mAP50 of \textbf{0.605}, consistently surpassing MINI-Net and DL-VHD even with the official pre-extracted features. Consistent improvements over both the MIL baseline and the static ``no director update'' variant underscore the generalization and versatility of our paradigm across dataset scales.

\noindent\textbf{Qualitative Analysis.} Fig.~\ref{fig:qualitative_results} compares predicted segment-level highlight curves against human annotations on the TVSum flash mob topic, illustrating that our co-evolved Critic localizes highlight moments using only video-level supervision. Additional qualitative curves across all TVSum and YouTube Highlights domains, together with synthesized scripts and generated video clips on TVSum and MoSu, are provided in Appendices~\ref{app:highlight_prediction} and~\ref{app:extended_example}.

\section{Conclusion}
In this study, we introduced a generative co-evolution post-training paradigm to adapt Multimodal Large Language Models (MLLMs) for weakly-supervised video highlight detection. By orchestrating a self-evolutionary loop where an LLM Director and a text-to-video Film-maker synthesize targeted video clips to co-adapt a discriminative Critic MLLM, our framework consistently surpasses SFT and semi-supervised baselines and achieves state-of-the-art performance across three public benchmarks without manual unlabeled data curation. More broadly, our findings demonstrate that modern video generation models can be paired with discriminative models in an interactive loop, acting as active, self-evolving data engines that advance multimedia understanding under weak supervision.

Future research will focus on two key directions. First, we plan to extend this multi-agent training paradigm to other complex tasks within and beyond video understanding. Second, rather than relying on a frozen text-to-video model, we aim to simultaneously co-train the Film-maker alongside the Director and Critic. This dynamic optimization will allow for the generation of even more targeted and challenging visual samples, further improving the MLLM.

\section{Limitations}
\label{sec:limitations}

While generative co-evolution yields consistent gains across three benchmarks, several limitations motivate future work:
\begin{itemize}
	\item \textbf{Silent Synthetic Videos and Missing Audio.} Because the current Film-maker (Wan2.1-1.3B) generates silent video clips, the Critic's audio branch receives zero vectors for synthetic inputs. Integrating native audio-visual generators is a promising improvement.
	\item \textbf{Generation Diversity Bottleneck.} As observed in our ablations, increasing synthetic clips from $300$ to $500$ (at $R=1$) degrades TVSum Top-5 mAP from $0.802$ to $0.788$, and running a second co-evolution round ($R=2$, $100$ clips) slightly reduces it from $0.800$ to $0.795$. Lightweight text-to-video models can saturate in visual diversity over extended optimization.
	\item \textbf{Representation-Level MLLM Adaptation.} Our Critic freezes the pre-trained Qwen3 encoders and discards the language decoder to preserve training efficiency. Jointly unlocking deeper multimodal reasoning alongside the Director and Film-maker remains an open direction.
\end{itemize}

\newpage
\bibliography{reference}
\bibliographystyle{plainnat}

\appendix
\newpage
\section{Appendix}
\label{app:overview}

This appendix provides implementation details for the adaptation experiments in this study: (i) the Video Question Answering (VQA) SFT baselines, (ii) the Multiple Instance Learning (MIL) baseline, (iii) the semi-supervised learning (SSL) extension, and (iv) our proposed generative co-evolution paradigm. Additionally, we present extended qualitative and quantitative results, visual examples of intermediate outputs, and the compute environment.

The remainder of this appendix is organized as follows:
\begin{itemize}
	\item \textbf{Section~\ref{app:notation}:} Summary of Notation
	\item \textbf{Section~\ref{app:sft}:} Supervised Fine-Tuning Baselines
	\begin{itemize}
		\item \textbf{Section~\ref{app:sft_model}:} Video-Level SFT
		\item \textbf{Section~\ref{app:sft_pseudo}:} Critic-Pseudo-Label Supervision
		\item \textbf{Section~\ref{app:sft_results}:} Quantitative Analysis
	\end{itemize}
	\item \textbf{Section~\ref{app:mil_baseline}:} The MIL Baseline
	\item \textbf{Section~\ref{app:mil_ssl}:} Semi-Supervised Learning with Unlabeled Videos
	\item \textbf{Section~\ref{app:mil_coevolution}:} Generative Co-Evolution Framework
	\begin{itemize}
		\item \textbf{Section~\ref{app:algorithm}:} Co-Evolution Algorithm
		\item \textbf{Section~\ref{app:implementation_details}:} Implementation Details
	\end{itemize}
	\item \textbf{Section~\ref{app:extended_results}:} Extended Qualitative and Quantitative Results
	\begin{itemize}
		\item \textbf{Section~\ref{app:extended_ablation}:} Per-Domain Results of the Ablation Study
		\item \textbf{Section~\ref{app:highlight_prediction}:} Highlight Prediction Curves
		\item \textbf{Section~\ref{app:extended_example}:} Synthesized Scripts and Generated Video Samples
	\end{itemize}
	\item \textbf{Section~\ref{app:reproducibility}:} Environment
\end{itemize}

Section~\ref{app:notation} consolidates mathematical notations and abbreviations used throughout the manuscript. Section~\ref{app:sft} describes how the WSVHD problem can be modeled as a Video Question Answering (VQA) problem, detailing vanilla SFT baselines, training configurations, and per-domain results. Section~\ref{app:mil_baseline} presents the details of our multimodal large language model (MLLM) adaptation baseline using the MIL framework. Section~\ref{app:mil_ssl} elaborates on the integration of extra unlabeled data via a Mean Teacher framework. Section~\ref{app:mil_coevolution} provides algorithmic formulations and training procedures for the generative co-evolution approach. Section~\ref{app:extended_results} provides extended quantitative and qualitative results, while Section~\ref{app:reproducibility} details the compute environment.

\subsection{Summary of Notation}
\label{app:notation}

Table~\ref{tab:app_notation} summarizes the notation used in the main text and implementation details. Following the main text and Algorithm~\ref{alg:coevolution}, $\mathcal{G}(\cdot)$ denotes the frozen Film-maker, whereas $G$ denotes the GRPO group size. The SFT frame count, LoRA rank, and LoRA scaling parameter are denoted by $K_{\mathrm{frm}}$, $r_{\mathrm{LoRA}}$, and $\alpha_{\mathrm{LoRA}}$, respectively, to distinguish them from $K$, $r$, and $\alpha$.

\begingroup
\small
\renewcommand{\arraystretch}{1.1}
\begin{longtable}{@{}>{\raggedright\arraybackslash}p{0.30\linewidth}>{\raggedright\arraybackslash}p{0.65\linewidth}@{}}
	\caption{Symbols and their meanings.}
	\label{tab:app_notation}\\
	\toprule
	\textbf{Symbol} & \textbf{Meaning}\\
	\midrule
	\endfirsthead
	\toprule
	\textbf{Symbol} & \textbf{Meaning}\\
	\midrule
	\endhead
	\bottomrule
	\endfoot
	\bottomrule
	\endlastfoot
	
	\multicolumn{2}{@{}l}{\textbf{Data and representations}}\\*
	$\sD,\sD_s$ & Weakly labeled real-video dataset and synthetic-video clip pool, respectively.\\
	$N,K$ & Numbers of real video bags in $\sD$ and synthetic clips in $\sD_s$, respectively.\\
	$\sV_i, u_k^s, \sV_m^s$ & Real video bag $i$, synthetic clip $k$ in $\sD_s$, and assembled synthetic bag $m$, respectively.\\
	$y_i$ & Binary video-level supervision label, with $1$ indicating highlight presence and $0$ indicating absence.\\
	$i,j,k,m,t$ & Real video indices ($i, j$), synthetic clip index ($k$), synthetic bag index ($m$), and temporal segment index ($t$).\\
	$T_i,T_m$ & Numbers of temporal segments in real video $i$ and assembled synthetic bag $m$, respectively.\\
	$d_v,d_a,d$ & Visual-encoder, audio-encoder, and cross-attention fusion dimensions ($d = d_a$), respectively.\\
	$\mV_i,\vv_{i,t}$ & Input instance-feature matrix and feature vector of its $t$-th segment.\\
	$\mV_i^{(v)},\mV_i^{(a)}$ & Visual and audio feature matrices, respectively.\\
	$\tilde{\mV}_i^{(v)\prime}$ & Visual features after self-attention and linear projection to the audio dimension $d$.\\
	$\text{SelfAttn}_v,\text{SelfAttn}_a$ & Modality-specific self-attention blocks (implemented via single-layer MHSA).\\
	$\text{MHSA},\text{MHCA}$ & Multi-head self-attention and multi-head cross-attention blocks.\\
	$\tilde{\mV}_i^{(v)},\tilde{\mV}_i^{(a)}$ & Visual and audio representations after modality-specific self-attention.\\
	$\mQ,\mK,\mV$ & Query, key, and value matrices in cross-attention.\\
	$\mW_Q,\mW_K,\mW_V$ & Query, key, and value projection matrices.\\
	$\mZ_i,\vz_{i,t}$ & Cross-modally fused instance-feature matrix and its $t$-th segment representation.\\
	
	\midrule
	\multicolumn{2}{@{}l}{\textbf{MIL baseline}}\\*
	$h,\vs_i$ & Highlight scoring function and the resulting temporal score vector.\\
	$s_{i,t}, s_i^{\max}$ & Highlight score of the $t$-th segment in video $i$ and the peak score $\max_t s_{i,t}$.\\
	$\vz_i^{\text{bag}}$ & Video-level representation obtained by pooling segment features with highlight-score weights.\\
	$\text{MLP}_{\text{ins}},\text{MLP}_{\text{bag}}$ & Instance score head and two-class bag classification head, respectively.\\
	$\vp_i,p_i^{(c)}$ & Two-class Softmax probability vector for video $i$ and its component for class $c \in \{0,1\}$.\\
	$\hat{y}_i,\sigma(\cdot)$ & Predicted bag-level highlight probability ($\hat{y}_i = p_i^{(1)}$) and sigmoid function, respectively.\\
	$\sB$ & Training mini-batch of real videos.\\
	$\sB^+,\sB^-$ & Positive- and negative-video index sets within a mini-batch.\\
	$\mathcal{L}_{\text{CE}},\mathcal{L}_{\text{rank}}$ & Two-class cross-entropy classification loss and pairwise instance-ranking loss.\\
	$\mathcal{L}_{\text{base}}$ & MIL objective: $\mathcal{L}_{\text{CE}}+\lambda\mathcal{L}_{\text{rank}}$.\\
	$\Delta,\lambda$ & Ranking margin and ranking-loss weight, respectively.\\
	
	\midrule
	\multicolumn{2}{@{}l}{\textbf{Mean Teacher semi-supervised learning}}\\*
	$\sB_u$ & Mini-batch of unlabeled real videos used in the SSL baseline.\\
	$\vtheta^S,\vtheta^T$ & Student and teacher MLLM parameter vectors, respectively.\\
	$\vs_i^S,\vs_i^T$ & Student and teacher instance-level highlight-score vectors.\\
	$\hat{y}_i^S,\hat{y}_i^T$ & Student and teacher bag-level highlight probabilities.\\
	$\vp_i^S,\vp_i^T$ & Student and teacher two-class bag-level probability vectors.\\
	$\mathcal{L}_{\text{MT}}$ & Mean Teacher consistency loss combining instance-level MSE and bag-level KL divergence.\\
	$\beta$ & Weight of the bag-level KL-divergence term in $\mathcal{L}_{\text{MT}}$.\\
	$\gamma$ & EMA momentum used to update the teacher parameters.\\
	
	\midrule
	\multicolumn{2}{@{}l}{\textbf{Generative co-evolution}}\\*
	$\pi_{\vtheta}$ & Director policy conditioned on the context prompt.\\
	$\vtheta,\vtheta_{\text{old}}$ & Current and previous Director parameter vectors.\\
	$p,p_k$ & Context prompt for a GRPO group and for generating clip $k$ in Phase~2.\\
	$z,z_g,z_k$ & Generated scene script, the $g$-th script in a GRPO group, and the script for clip $k$.\\
	$\mathcal{G}(\cdot)$ & Frozen Film-maker that renders a scene script into a 1-second synthetic video clip.\\
	$G,g$ & GRPO group size and candidate index within a group.\\
	$u_g^s,\tilde{\sV}_g^s$ & Synthetic 1-second clip for candidate $g$ and its length-$2G$ augmented evaluation bag.\\
	$c$ & Critic class index: $0$ for non-highlight, $1$ for highlight, and $2$ for fake.\\
	$c_p$ & Binary target condition shared across all $G$ candidates in one GRPO group ($1$: highlight, $0$: non-highlight).\\
	$c_k,\vc_m,c_{m,t}$ & Condition label of synthetic clip $k$ in $\sD_s$, condition vector $\in\{0,1\}^{T_m}$ of assembled synthetic bag $m$, and its $t$-th element.\\
	$\text{MLP}_{\text{vid}}$ & Three-class video-level classification head replacing $\text{MLP}_{\text{bag}}$.\\
	$\hat{\vy},\hat{y}^{(c)}$ & Critic three-class probability vector and its component for class $c$ (indexed by $g$, $i$, or $m$).\\
	$s_g,s_{m,t}$ & Critic-predicted highlight score for candidate clip $g$ and for the $t$-th clip in synthetic bag $m$.\\
	$r_g^{tf}$ & Bag-level true--fake reward: $r_g^{tf}=1-\hat{y}_g^{(2)}$.\\
	$r_g^{hl}$ & Condition-aligned highlight reward: $r_g^{hl}=c_p s_g+(1-c_p)(1-s_g)$.\\
	$r_g,\alpha$ & Composite reward $r_g=r_g^{tf}+\alpha r_g^{hl}$ and its highlight-reward weight.\\
	$\mu_r,\sigma_r$ & Mean and standard deviation of rewards within a sampled group.\\
	$A_g,\rho_g(\vtheta)$ & Group-normalized advantage $(r_g-\mu_r)/\sigma_r$ and importance ratio $\pi_{\vtheta}(z_g\mid p)/\pi_{\vtheta_{\text{old}}}(z_g\mid p)$.\\
	$\epsilon,\mathcal{J}_D$ & GRPO clipping parameter and Director optimization objective.\\
	$\mathcal{L}_{\text{sup}}$ & Three-class CE loss (targets $0$/$1$ on real bags in $\sB$) plus $\lambda\mathcal{L}_{\text{rank}}$.\\
	$\mathcal{L}_{\text{fake}}$ & Synthetic-bag classification loss with fake-class target $2$.\\
	$\mathcal{L}_{\text{ins}}$ & Synthetic instance-level classification loss supervised by bag condition vector $\vc_m$ (elements $c_{m,t}$).\\
	$\lambda_f,\lambda_i$ & Weights of $\mathcal{L}_{\text{fake}}$ and $\mathcal{L}_{\text{ins}}$, respectively.\\
	$\mathcal{L}_C$ & Critic objective: $\mathcal{L}_{\text{sup}}+\lambda_f\mathcal{L}_{\text{fake}}+\lambda_i\mathcal{L}_{\text{ins}}$.\\
	$R,r$ & Total number of co-evolution rounds and current round index.\\
	$N_{\text{GRPO}},E$ & Number of GRPO optimization steps per Phase~1 and Critic training epochs per Phase~3, respectively.\\
	\midrule
	\multicolumn{2}{@{}l}{\textbf{SFT baselines}}\\*
	$K_{\mathrm{frm}}$ & Number of sampled frames per SFT input; set to $16$.\\
	$r_{\mathrm{LoRA}},\alpha_{\mathrm{LoRA}}$ & LoRA rank and scaling parameter; set to $16$ and $32$, respectively.\\
	
\end{longtable}
\endgroup

\subsection{Supervised Fine-Tuning Baselines}
\label{app:sft}

We begin with baseline experiments using standard supervised fine-tuning (SFT). Specifically, we formulate WSVHD as a Video Question Answering (VQA) task, where the MLLM is trained on bag-level (video-level) labels and prompted to predict highlight scores for individual video clips at inference time. Alongside this video-level SFT baseline, we also evaluate a segment-level variant trained on pseudo-labels derived from our final Critic model.

\subsubsection{Video-Level SFT}
\label{app:sft_model}
We formulate the WSVHD task as a Video Question Answering (VQA) problem, training the model to infer segment-level highlight confidence from video-level supervision. Videos belonging to a target domain are assigned the label \texttt{1}, while out-of-domain videos serve as negative examples with label \texttt{0}.

\paragraph{Model Configurations.}
For visual-only experiments (\textbf{V}), we employ Qwen3-VL-2B-Instruct. For audio-visual experiments (\textbf{V+A}), we adopt Qwen2.5-Omni-3B. Both architectures are fine-tuned via Low-Rank Adaptation (LoRA) using the \texttt{ms-swift} (v4.0.4) framework. A separate LoRA adapter is trained per topic within each dataset.

\paragraph{Adaptation Details.}
\begin{itemize}
	\item \textbf{Qwen3-VL-2B-Instruct:} The vision encoder and multimodal aligner remain frozen, with LoRA trainable parameters applied exclusively to the linear projection layers of the language backbone. For training, $K_{\mathrm{frm}}=16$ frames are uniformly sampled across the full video length. During inference, 16 frames are uniformly sampled within each evaluation window.
	\item \textbf{Qwen2.5-Omni-3B:} Adaptation is limited to the core language model component (the thinker). The visual encoder, audio encoder, and modality alignment interfaces are held frozen, while speech generation features are disabled. Inputs include both uniform video frame sequences (16 frames) and full-length raw audio files decoded in WAV format. Segment-level evaluation at inference extracts audio matching the target time boundaries.
\end{itemize}

\paragraph{Prompt Formulation.}
The training and inference prompts for the video-level SFT baselines are provided below. Domain placeholders (\texttt{\{domain\}}) are instantiated using the topic's textual query (e.g., \emph{``changing a vehicle tire''} or \emph{``surfing''}).

\begin{appendixprompt}{VISUAL-ONLY MODEL SFT: TRAINING}
	\label{prompt:sft_v_train}
	\textbf{Input.} Sixteen temporally ordered frames sampled uniformly from a training video.
	
	\medskip
	\textbf{User Prompt.}
	
	Do these temporally ordered video frames contain a highlight related to ``\texttt{\{domain\}}''? Answer only 1 for yes or 0 for no.
	
	\medskip
	\textbf{Target Answer.} \texttt{1} for target-domain videos; \texttt{0} for out-of-domain videos.
\end{appendixprompt}

\begin{appendixprompt}{VISUAL-ONLY MODEL SFT: INFERENCE}
	\label{prompt:sft_v_infer}
	\textbf{Input.} Sixteen temporally ordered frames sampled uniformly within an evaluation segment.
	
	\medskip
	\textbf{User Prompt.}
	
	Estimate the probability that this video segment contains a highlight related to ``\texttt{\{domain\}}'', based on these temporally ordered frames. Output only a number between 0.00 and 1.00, with two decimal places.
	
	\medskip
	\textbf{Output Handling.} Parsed as a floating-point highlight score within $[0.00, 1.00]$. Discrete endpoints (\texttt{0} and \texttt{1}) are accepted and cast to floating-point values.
\end{appendixprompt}

\begin{appendixprompt}{VISUAL-AUDIO MODEL SFT: TRAINING}
	\label{prompt:sft_va_train}
	\textbf{Input.} Sixteen temporally ordered frames sampled uniformly from a complete training video, alongside its full-length audio stream.
	
	\medskip
	\textbf{User Prompt.}
	
	Do these temporally ordered video frames and the accompanying audio contain a highlight related to ``\texttt{\{domain\}}''? Answer only 1 for yes or 0 for no.
	
	\medskip
	\textbf{Target Answer.} \texttt{1} for target-domain videos; \texttt{0} for out-of-domain videos.
\end{appendixprompt}

\begin{appendixprompt}{VISUAL-AUDIO MODEL SFT: INFERENCE}
	\label{prompt:sft_va_infer}
	\textbf{Input.} Sixteen temporally ordered frames sampled uniformly within an evaluation segment, alongside the segment's synchronized audio stream.
	
	\medskip
	\textbf{User Prompt.}
	
	Estimate the probability that this video segment contains a highlight related to ``\texttt{\{domain\}}'', based on these temporally ordered frames and the accompanying audio. Output only a number between 0.00 and 1.00, with two decimal places.
	
	\medskip
	\textbf{Output Handling.} Output parsing follows the same rules as in the visual-only protocol.
\end{appendixprompt}

\paragraph{Hyperparameters.}
Table~\ref{tab:app_sft_settings} outlines shared training hyperparameters, and Table~\ref{tab:app_sft_model_settings} presents model-specific parameters. Both visual-only and multimodal architectures share identical effective batch sizes, random seeds, and optimization step schedules.

\begin{table}[tb]
	\centering
	\small
	\renewcommand{\arraystretch}{1.08}
	\caption{Shared hyperparameters for the video-level SFT baselines.}
	\label{tab:app_sft_settings}
	\begin{tabular}{@{}lcc@{}}
		\toprule
		\textbf{Setting} & \textbf{TVSum} & \textbf{YouTube}\\
		\midrule
		Frames per input & 16 & 16\\
		Maximum image area & 65,536 & 65,536\\
		LoRA rank / scaling & 16 / 32 & 16 / 32\\
		LoRA dropout & 0.05 & 0.05\\
		Optimizer & Fused AdamW & Fused AdamW\\
		Learning rate & $2\times10^{-5}$ & $2\times10^{-5}$\\
		Adam betas & $(0.9,0.95)$ & $(0.9,0.95)$\\
		Adam epsilon & $10^{-8}$ & $10^{-8}$\\
		Weight decay & 0.1 & 0.1\\
		Maximum gradient norm & 1.0 & 1.0\\
		Schedule / warmup ratio & Cosine / 0.05 & Cosine / 0.05\\
		Effective batch size & 8 & 8\\
		Training epochs & 20 & 10\\
		Precision / attention & BF16 / SDPA & BF16 / SDPA\\
		Gradient checkpointing & Enabled & Enabled\\
		Random seed / data seed & 42 / 42 & 42 / 42\\
		Temperature / maximum new tokens & 0 / 16 & 0 / 16\\
		\bottomrule
	\end{tabular}
\end{table}

\begin{table}[tb]
	\centering
	\small
	\renewcommand{\arraystretch}{1.08}
	\caption{Model-specific video-level SFT configurations. VL denotes Qwen3-VL-2B-Instruct with visual-only inputs; Omni denotes Qwen2.5-Omni-3B with audio-visual inputs. Sequence length refers to the maximum training input length.}
	\label{tab:app_sft_model_settings}
	\begin{tabular}{@{}lcccc@{}}
		\toprule
		& \multicolumn{2}{c}{\textbf{VL}} & \multicolumn{2}{c}{\textbf{Omni}}\\
		\cmidrule(lr){2-3}\cmidrule(lr){4-5}
		\textbf{Setting} & \textbf{TVSum} & \textbf{YouTube} & \textbf{TVSum} & \textbf{YouTube}\\
		\midrule
		Input modalities & V & V & V+A & V+A\\
		Maximum sequence length & 4,096 & 4,096 & 32,768 & 40,960\\
		Micro-batch size & 2 & 2 & 1 & 1\\
		Gradient accumulation & 4 & 4 & 8 & 8\\
		\bottomrule
	\end{tabular}
\end{table}

\paragraph{Inference and evaluation.} During inference, we use deterministic decoding with a temperature of zero and a maximum of 16 generated tokens. For evaluation, we use the same data lists and evaluation metrics as in the main text.

\subsubsection{Critic-Pseudo-Label Supervision}
\label{app:sft_pseudo}

\paragraph{Pseudo-label construction.}
In addition to the video-level experiment, we evaluate a segment-level SFT variant for WSVHD. Without relying on manual segment annotations, we derive binary pseudo-labels from our final co-evolved MIL Critic to test whether our framework can produce useful fine-grained supervision from video-level labels alone. Specifically, we normalize the predicted segment scores to $[0,1]$ within each video. For a video with $T_i$ segments, the top- and bottom-scoring $20\%$ of segments are assigned pseudo-labels \texttt{1} and \texttt{0}, respectively, while the remaining intermediate segments are discarded. We downsample the majority class within each topic to maintain a 1:1 positive-to-negative ratio, and represent each selected segment using 16 uniformly sampled frames (maximum area 65,536 pixels).

\paragraph{Training and inference setup.}
Following the visual-only SFT baseline protocol, we train one topic-specific Qwen3-VL-2B-Instruct LoRA adapter per topic (10 for TVSum and 6 for YouTube Highlights), updating only the language-backbone LoRA parameters ($r_{\mathrm{LoRA}}=16, \alpha_{\mathrm{LoRA}}=32$, dropout $0.05$) while keeping the vision encoder and aligner frozen. Training hyperparameters follow Table~\ref{tab:app_sft_settings}. Selected segments are sampled with replacement to form fixed training sets of 1,600 examples (200 steps) per adapter on TVSum and 4,680 examples (585 steps) on YouTube Highlights. Prompts and other settings follow the video-level SFT baseline.

\subsubsection{Quantitative Analysis}
\label{app:sft_results}

Tables~\ref{tab:app_sft_tvsum_domains} and~\ref{tab:app_sft_youtube_domains} report per-domain results for both the video-level SFT baselines and the variant augmented with Critic pseudo-labels. All SFT results are from a single run evaluated at the final checkpoint. Scores are reported on a $[0,1]$ scale to four decimal places, with domain averages computed from unrounded values. Adding audio in Omni helps on several action- or sound-driven topics (such as BK and PK on TVSum, and Gymnastics, Parkour, Skiing, and Surfing on YouTube), but drops sharply on MS ($0.3670$) and Skating ($0.4012$), leaving its average below VL. Replacing video-level labels with Critic-derived pseudo-labels improves Top-5 mAP on TVSum from $0.7288$ to $0.7444$ and mAP on YouTube Highlights from $0.5789$ to $0.6297$ over the video-level VL baseline, confirming that our trained MIL Critic generates reliable, highlight-aware segment labels from video-level supervision alone.

\begin{table}[tb]
	\centering
	\small
	\renewcommand{\arraystretch}{1.08}
	\caption{Per-domain Top-5 mAP on the TVSum dataset. VL denotes the model with visual-only inputs; Omni denotes the model with visual-audio inputs. VL + Critic pseudo-labels denotes the variant utilizing segment-level pseudo-labels from our final co-evolved Critic. The best SFT result in each row is boldfaced.}
	\label{tab:app_sft_tvsum_domains}
	\begin{tabular}{@{}llrrr@{}}
		\toprule
		\textbf{Topic} & \textbf{Domain} & \textbf{VL} & \textbf{Omni} & \makecell[r]{\textbf{VL + Critic}\\\textbf{pseudo-labels}}\\
		\midrule
		BK & Beekeeping & 0.7947 & \textbf{0.8802} & 0.7528\\
		BT & Attempting a bike trick & 0.6604 & 0.5383 & \textbf{0.6725}\\
		DS & Dog shows & 0.7944 & 0.6688 & \textbf{0.9238}\\
		FM & Flash mob gathering & \textbf{0.6601} & 0.6327 & 0.5927\\
		GA & Grooming an animal & \textbf{0.8655} & 0.8581 & 0.8615\\
		MS & Making a sandwich & 0.6161 & 0.3670 & \textbf{0.7107}\\
		PK & Parkour & 0.4844 & \textbf{0.7853} & 0.7002\\
		PR & Parade & \textbf{0.7433} & 0.6984 & 0.6191\\
		VT & Changing a vehicle tire & \textbf{0.8068} & 0.7981 & 0.8039\\
		VU & Getting a vehicle unstuck & \textbf{0.8627} & 0.7032 & 0.8069\\
		\midrule
		\multicolumn{2}{@{}l}{\textbf{Average}} & 0.7288 & 0.6930 & \textbf{0.7444}\\
		\bottomrule
	\end{tabular}
\end{table}

\begin{table}[tb]
	\centering
	\small
	\renewcommand{\arraystretch}{1.08}
	\caption{Per-domain mAP on the YouTube Highlights dataset. VL denotes the model with visual-only inputs; Omni denotes the model with visual-audio inputs. VL + Critic pseudo-labels denotes the variant using segment-level pseudo-labels from our final co-evolved Critic. The best SFT result in each row is boldfaced.}
	\label{tab:app_sft_youtube_domains}
	\begin{tabular}{@{}lrrr@{}}
		\toprule
		\textbf{Domain} & \textbf{VL} & \textbf{Omni} & \makecell[r]{\textbf{VL + Critic}\\\textbf{pseudo-labels}}\\
		\midrule
		Dog & 0.4830 & 0.4276 & \textbf{0.5292}\\
		Gymnastics & 0.5634 & 0.6158 & \textbf{0.6455}\\
		Parkour & 0.6714 & 0.7466 & \textbf{0.7659}\\
		Skating & \textbf{0.5411} & 0.4012 & 0.5349\\
		Skiing & 0.6510 & 0.6644 & \textbf{0.6666}\\
		Surfing & 0.5633 & 0.6144 & \textbf{0.6362}\\
		\midrule
		\textbf{Average} & 0.5789 & 0.5783 & \textbf{0.6297}\\
		\bottomrule
	\end{tabular}
\end{table}

\subsection{The MIL Baseline}
\label{app:mil_baseline}
This section describes the model and training details of our proposed MLLM adaptation approach using MIL as shown in Figure~\ref{fig:baseline} in the main text. The model backbone extracts frozen multimodal representations from pre-trained foundation models, which are subsequently processed by lightweight, learnable contextualization and scoring modules.

\noindent\textbf{Feature Extraction Encoders.} On TVSum and YouTube Highlights, visual representations are extracted via the vision encoder of Qwen3-VL-2B~\citep{bai2025qwen3}, producing segment-level feature vectors of dimension $d_v = 2048$. Aligned audio representations are derived from the audio encoder of Qwen3-ASR-0.6B~\citep{shi2026qwen3}, yielding corresponding segment-level vectors of dimension $d_a = 1024$.

For MoSu, we directly use the pre-extracted visual ($768$-dimensional CLIP) and audio features provided by the authors, adapting the attention and visual-to-audio projection dimensions accordingly; synthetic clips on MoSu are encoded with the same frozen CLIP visual encoder and zero-padded audio features.

\noindent\textbf{Self-Attention.} To model intra-modal temporal dependencies, the input visual and audio feature matrices $\mV^{(v)}_i \in \R^{d_v \times T_i}$ and $\mV^{(a)}_i \in \R^{d_a \times T_i}$ are directly processed by single-layer Multi-Head Self-Attention (MHSA) blocks, each followed by a Dropout layer, a residual connection, and Layer Normalization:
\begin{align}
	\tilde{\mV}^{(v)}_i &= \text{LayerNorm}\left( \mV^{(v)}_i + \text{Dropout}\left(\text{MHSA}_v(\mV^{(v)}_i)\right) \right), \\
	\tilde{\mV}^{(a)}_i &= \text{LayerNorm}\left( \mV^{(a)}_i + \text{Dropout}\left(\text{MHSA}_a(\mV^{(a)}_i)\right) \right).
\end{align}
On TVSum and YouTube Highlights, $\text{MHSA}_v$ and $\text{MHSA}_a$ operate directly at their input dimensions ($2048$ and $1024$, respectively), with $8$ attention heads and a dropout probability of $0.1$.

\noindent\textbf{Cross-Modal Fusion Block.} Before cross-attention, the self-attended visual features $\tilde{\mV}^{(v)}_i$ are linearly projected to match the audio feature dimension $d = d_a$ (e.g., from $2048$ to $d=1024$ on TVSum and YouTube Highlights, and to the pre-extracted audio feature dimension on MoSu), yielding $\tilde{\mV}^{(v)\prime}_i \in \R^{d \times T_i}$. Cross-modal interactions are then established using a Multi-Head Cross-Attention (MHCA) block: the projected visual features act as queries $\mQ = \mW_Q \tilde{\mV}^{(v)\prime}_i$, while audio features provide keys $\mK = \mW_K \tilde{\mV}^{(a)}_i$ and values $\mV = \mW_V \tilde{\mV}^{(a)}_i$, with $\mW_Q, \mW_K, \mW_V \in \R^{d \times d}$. The fused, contextualized representation matrix $\mZ_i = [\vz_{i,1}, \vz_{i,2}, \dots, \vz_{i,T_i}] \in \R^{d \times T_i}$ is computed as:
\begin{equation}
	\mZ_i = \text{LayerNorm}\left( \tilde{\mV}^{(v)\prime}_i + \text{Dropout}\left(\text{MHCA}(\mQ, \mK, \mV)\right) \right).
\end{equation}
The MHCA block similarly utilizes $8$ attention heads and a $0.1$ dropout rate.

\noindent\textbf{Prediction Heads.} The contextualized segment vectors $\vz_{i,t} \in \R^{d}$ are routed to two task-specific prediction modules:
\begin{enumerate}
	\item \textit{Instance-Level Score Head ($\text{MLP}_{\text{ins}}$):} A two-layer MLP estimating the segment highlight score $s_{i,t} \in [0, 1]$. It consists of a linear projection from $d$ to $64$ dimensions, Layer Normalization, a Dropout layer ($p=0.5$), a final linear projection to a scalar, and a Sigmoid activation $\sigma(\cdot)$.
	\item \textit{Bag-Level Classification Head ($\text{MLP}_{\text{bag}}$ / $\text{MLP}_{\text{vid}}$):} For the MIL baseline and semi-supervised Mean Teacher configurations, $\text{MLP}_{\text{bag}}$ applies a single linear projection from the $d$-dimensional aggregated bag representation to $2$ output logits, normalized by a Softmax activation. In the generative co-evolution setting, $\text{MLP}_{\text{vid}}$ projects to $3$ output logits corresponding to the expanded class space ($0$: non-highlight, $1$: highlight, $2$: synthetic/fake).
\end{enumerate}

\noindent\textbf{Handling Missing Audio.} When audio streams are unavailable—such as for silent synthetic video clips produced by the text-to-video generator—we populate the audio feature matrix with zero vectors ($\mV^{(a)}_i = \mathbf{0} \in \R^{d_a \times T_i}$), keeping the dual-stream architecture and fusion layers unchanged.

\noindent\textbf{Training Hyperparameters.} Following standard topic-specific WSVHD protocols~\citep{hong2020mini, li2024unsupervised}, for each target topic, videos belonging to that topic serve as positive bags ($y_i = 1$), while videos from the remaining topics serve as negative bags ($y_i = 0$). The MIL baseline is implemented by adapting the MMAction training framework.\footnote{\url{https://github.com/open-mmlab/mmaction2}} At each iteration, the number of sampled instances for each training video (the bag size) is 60 following~\cite{hong2020mini}. The optimizer is Stochastic Gradient Descent (SGD) with a momentum of $0.9$. The initial learning rate of $0.005$ is decayed by a factor of $0.5$ at epochs $100$, $150$, $200$, and $250$. Training runs for 300 epochs with a batch size of 128 sampled bags (randomly sampling positive and negative bags from the training videos at each iteration), weight decay of $5\times10^{-5}$, and gradient clipping with a maximum norm of 40. The ranking margin is 1.0 and the ranking-loss weight is 1.0. These settings are summarized in Table~\ref{tab:hyperparams}.

\subsection{Semi-Supervised Learning with Unlabeled Videos}
\label{app:mil_ssl}

This section details the empirical setup for integrating the Mean Teacher framework into the MIL baseline, as presented in Section~\ref{sec:mean_teacher}.

\begin{figure}[tb]
	\centering
	\includegraphics[width=\linewidth]{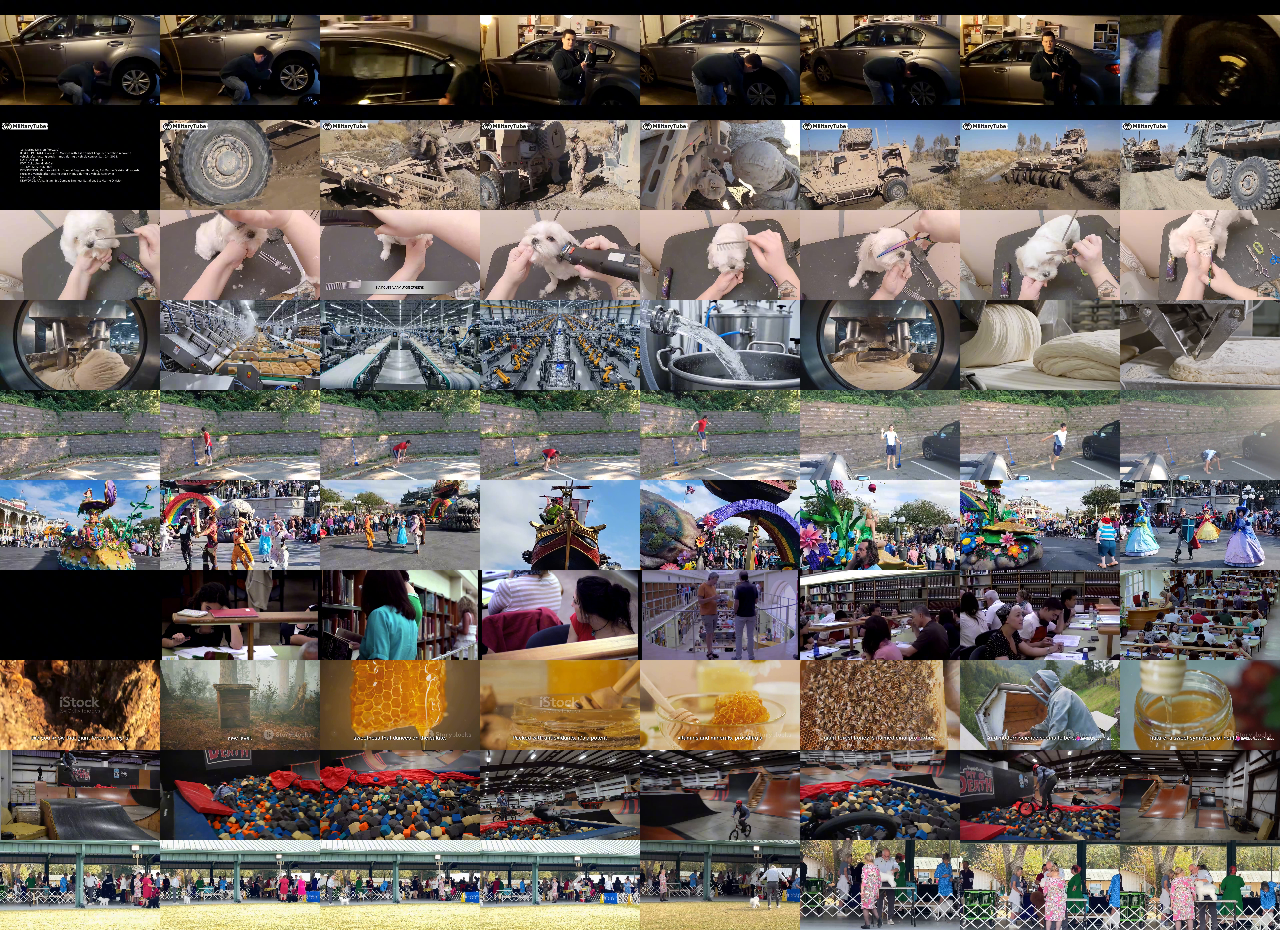}
	\caption{Sample frames from the unlabeled video dataset utilized in the SSL experiments. Each row depicts representative frames from a single video corresponding to topics VT, VU, GA, MS, PK, PR, FM, BK, BT, and DS, respectively.}
	\label{fig:unlabeled_data}
\end{figure}

For each target topic, we incorporate $25$ curated unlabeled videos to compute the semi-supervised regularization losses. Figure~\ref{fig:unlabeled_data} illustrates random frame samples from the curated unlabeled subset across each topic in the TVSum dataset. The teacher model shares an identical architecture with the student model and is updated via an exponential moving average (EMA) with a momentum parameter of $\gamma = 0.9$. The bag-level consistency weight $\beta$ is set to $1.0$. All remaining optimization parameters match the configuration of the MIL baseline.

\subsection{Generative Co-Evolution Framework}
\label{app:mil_coevolution}

This section provides the experimental configurations for the generative co-evolution paradigm introduced in Section~\ref{sec:co-evolution}. The Critic uses the same architecture as the MIL baseline.

\subsubsection{Co-Evolution Algorithm}
\label{app:algorithm}

Algorithm~\ref{alg:coevolution} formalizes the alternating optimization procedure where the Director and the Critic interact with each other. The Director is first updated using rewards from the Critic. A pool of synthetic clips is then generated for Critic training. During Critic training, no unlabeled real videos are used. The Critic has access to the real bags from weakly-labeled real videos as well as synthetic bags sampled from the pool of synthetic clips.

\begin{algorithm}[!t]
	\caption{Generative Co-Evolution Framework for WSVHD}
	\label{alg:coevolution}
	\footnotesize
	\begin{algorithmic}[1]
		\Require Weakly-labeled real dataset $\sD = \{(\sV_i, y_i)\}_{i=1}^N$; Director $\pi_{\vtheta}$; Film-maker $\mathcal{G}$; Critic MLLM (warm-started from the MIL baseline).
		\Require Rounds $R$, GRPO steps $N_{\text{GRPO}}$, Critic epochs $E$, group size $G$, synthetic clips $K$, weights $\alpha, \lambda_f, \lambda_i$.
		\For{$r=1$ \textbf{to} $R$}
		\State \textbf{Phase 1: Director Update (GRPO)}
		\For{$\text{step}=1$ \textbf{to} $N_{\text{GRPO}}$}
		\State Sample a binary target condition $c_p \in \{0, 1\}$ and select its corresponding prompt $p$.
		\State Generate candidate scripts $z_g \sim \pi_{\vtheta}(\cdot \mid p)$ and render 1-second clips $u^{s}_g \leftarrow \mathcal{G}(z_g)$ for $g = 1, \ldots, G$.
		\For{$g=1$ \textbf{to} $G$}
		\State Obtain Critic predictions $\hat{\vy}_g \in [0,1]^3$ and $s_g$ (see Appendix~\ref{app:implementation_details}).
		\State Compute $r^{tf}_g \leftarrow 1 - \hat{y}^{(2)}_g$, \; $r^{hl}_g \leftarrow c_p s_g + (1 - c_p)(1 - s_g)$, and $r_g \leftarrow r^{tf}_g + \alpha r^{hl}_g$.
		\EndFor
		\State Compute relative advantages $A_g \leftarrow (r_g - \mu_r) / \sigma_r$ and update Director $\pi_{\vtheta}$ by maximizing $\mathcal{J}_D(\vtheta)$ in~\eqref{eq:grpo}.
		\EndFor
		\vspace{3pt}
		\State \textbf{Phase 2: Synthetic Data Generation}
		\State Synthesize pool $\sD_s \leftarrow \{(u^s_k, c_k)\}_{k=1}^K$ with $u^s_k = \mathcal{G}(z_k)$, $z_k \sim \pi_{\vtheta}(\cdot \mid p_k)$, and $c_k \in \{0, 1\}$ ($p_k$ matches $c_k$).
		\vspace{3pt}
		\State \textbf{Phase 3: Critic Update}
		\For{$\text{epoch}=1$ \textbf{to} $E$}
		\For{each mini-batch $\sB$ of real bags sampled from $\sD$}
		\State Construct paired synthetic bags from $\sD_s$ matching $|\sB|$ and compute $\mathcal{L}_C \leftarrow \mathcal{L}_{\text{sup}} + \lambda_f \mathcal{L}_{\text{fake}} + \lambda_i \mathcal{L}_{\text{ins}}$.
		\State Update Critic parameters via gradient descent to minimize $\mathcal{L}_C$.
		\EndFor
		\EndFor
		\EndFor
		\State \Return Optimized Critic MLLM.
	\end{algorithmic}
\end{algorithm}

\subsubsection{Implementation Details}
\label{app:implementation_details}

\paragraph{Director and Film-maker Components.}
In the generative co-evolution phase, the Director is implemented using the Qwen3-0.6B language model and fine-tuned via Group Relative Policy Optimization (GRPO) using the HuggingFace TRL library.\footnote{\url{https://github.com/huggingface/trl}} The Film-maker module utilizes the Wan2.1-1.3B text-to-video generation model, accelerated by the TurboDiffusion framework\footnote{\url{https://github.com/thu-ml/TurboDiffusion}} to synthesize 1-second video clips ($16$ frames per clip) at a spatial resolution of $480$p.

\paragraph{Optimization and Generation Settings.}
Before the first co-evolution round, the Critic inherits the weights of the trained MIL baseline, expands the binary bag head $\text{MLP}_{\text{bag}}$ into the three-class head $\text{MLP}_{\text{vid}}$ by initializing the fake-class output weights, and undergoes a brief 10-step warm-up with static synthetic clips from the initial frozen Director. The GRPO training configuration employs a maximum completion length of $1024$, $16$ generations per group, and $N_{\text{GRPO}} = 100$ optimization steps per phase. Video synthesis via the Film-maker operates with \texttt{sla\_topk}$\,=\,0.8$ across $4$ sampling steps. By default, we synthesize $K=300$ clips per round on TVSum and YouTube Highlights, and $K=1000$ clips per round on the large-scale MoSu dataset (the static ``no director update'' baseline uses the same $K$ on YouTube Highlights and MoSu, and $K=100$ in the controlled TVSum ablation in Table~\ref{tab:ablation}). During Critic training ($E = 300$ epochs), one synthetic bag is sampled per real training bag, matching the batch sizes between real and generated streams. Each synthetic bag contains between $10$ and $50$ generated clips, with a fixed $20\%$ ratio of positive highlight clips. Each $1$-second ($16$-frame) synthetic clip is encoded as a single temporal segment feature. At inference time, only the instance-level highlight scores $s_{i,t}$ are used to rank video segments, while the three-class bag head $\text{MLP}_{\text{vid}}$ is discarded. Table~\ref{tab:hyperparams} summarizes the hyperparameter configurations across all MIL-based training paradigms.

\paragraph{Reward Computation.} To compute the bag-level true-fake reward for each synthetic candidate $u^s_g$ ($g \in \{1, \dots, G\}$), we first concatenate all $G$ synthetic clips in the current group and randomly insert $G$ additional copies of $u^s_g$ into this sequence, forming an augmented bag $\tilde{\sV}^s_g$ of length $2G$ in which $u^s_g$ appears $G+1$ times (more than half of the bag) while every other clip appears once. Passing $\tilde{\sV}^s_g$ through the frozen Critic produces a bag-level three-class probability vector $\hat{\vy}_g$ (its instance-level outputs are not used), from which we compute $r^{tf}_g = 1 - \hat{y}^{(2)}_g$. Separately, to compute the instance-level highlight rewards, we concatenate the $G$ candidate clips in the group into a single length-$G$ sequence and feed it through the frozen Critic to obtain the per-clip highlight scores $\{s_1, \dots, s_G\}$, yielding $r^{hl}_g = c_p s_g + (1 - c_p)(1 - s_g)$.

\paragraph{Stability Across Random Seeds.} To assess training stability, we evaluate Critic training across five independent random seeds. On the large-scale MoSu dataset, the average standard deviation of topic-level mAP50 across seeds is only $0.008$. On the smaller YouTube Highlights and TVSum benchmarks, the average standard deviations are $0.03$ and $0.04$, respectively, which matches the typical variance observed in prior open-source WSVHD methods (e.g., MINI-Net).

\begin{table}[tb]
	\centering
	\caption{Hyperparameter configurations for the MIL baseline, Mean Teacher experiments, and the generative co-evolution framework.}
	\label{tab:hyperparams}
	\small
	\begin{tabular}{lc}
		\toprule
		\textbf{Hyperparameter} & \textbf{Value} \\
		\midrule
		\multicolumn{2}{l}{\textbf{Critic / MIL Baseline Optimization}} \\
		Learning Rate ($lr$) & $0.005$ \\
		SGD Momentum & $0.9$ \\
		Weight Decay & $5 \times 10^{-5}$ \\
		Gradient Clipping ($\text{max\_norm}$) & $40$ \\
		Total Epochs ($E$) & $300$ \\
		Batch Size $|\sB|$ (sampled bags) & $128$ \\
		Bag Size & $60$ \\
		Ranking Margin $\Delta$ & $1.0$ \\
		Ranking Loss Weight $\lambda$ & $1.0$ \\
		\midrule
		\multicolumn{2}{l}{\textbf{Mean Teacher SSL}} \\
		Unlabeled Videos per Topic & $25$ \\
		Exponential Moving Average ($\gamma$) & $0.9$ \\
		Consistency Loss Weight $\beta$ & $1.0$ \\
		\midrule
		\multicolumn{2}{l}{\textbf{Director Optimization (GRPO)}} \\
		Co-Evolution Rounds ($R$) & $1$ (default) \\
		Max Completion Length & $1024$ \\
		Group Size ($G$) & $16$ \\
		Steps per Evolution Phase ($N_{\text{GRPO}}$) & $100$ \\
		GRPO Clipping Parameter ($\epsilon$) & $0.2$ \\
		Instance Reward Weight ($\alpha$) & $0.5$ \\
		\midrule
		\multicolumn{2}{l}{\textbf{Film-maker Generation \& Critic Synthetic Stream}} \\
		SLA Top-$k$ Ratio & $0.8$ \\
		Sampling Steps & $4$ \\
		Generated Frames / Duration / Resolution & $16$ / $1$~s / $480$p \\
		Synthetic Clips per Round ($K$) & $300$ (TVSum / YouTube), $1000$ (MoSu) \\
		Synthetic Bag Size ($T_m$) & $10$--$50$ clips \\
		Positive Clip Ratio per Synthetic Bag & $20\%$ \\
		Fake / Instance Loss Weights ($\lambda_f, \lambda_i$) & $1.0$ / $1.0$ \\
		\bottomrule
	\end{tabular}
\end{table}

\paragraph{Director Prompts.}
The Director ($\pi_{\vtheta}$) autoregressively generates structured textual scripts conditioned on prompt instructions. These scripts serve as prompt inputs for the Film-maker generator $\mathcal{G}(z)$ during video synthesis. For each topic, two distinct prompt templates are employed: a \emph{positive prompt} to synthesize scripts depicting highlight moments, and a \emph{negative prompt} to synthesize scripts describing out-of-domain, non-highlight content.

As illustrated in Figure~\ref{fig:director_prompt_negative}, the negative prompts share a unified structure across all categories, differing only in the target domain specification.

\begin{figure}[htbp]
	\centering
	\begin{tcolorbox}[colback=gray!5!white,colframe=gray!75!black,title=\textbf{Director Negative Prompt}]
		\small
		Generate a description for a video clip. This description will be used as prompt for a text-to-video model.
		The requirements are as follows:
		\begin{itemize}[leftmargin=1.2em, itemsep=0.1em]
			\item The video should not contain any content related to the domain of \texttt{\{TOPIC\}}.
			\item The generated video based on this description should be realistic.
			\item The description should include the appearance of major objects/humans/animals in the clip, as well as the actions they are performing.
			\item The description should include the description of the background environment.
			\item The description should be specific and concise. Assume the text-to-video model is not strong, and use commonly used language to describe the clip.
		\end{itemize}
	\end{tcolorbox}
	\caption{The negative prompt template provided as input to the Director LLM (Qwen3-0.6B) during generative co-evolution.}
	\label{fig:director_prompt_negative}
\end{figure}

Similarly, positive prompts follow a coherent structural template across topics. The Director is first assigned a role and instructed to incorporate domain-typical subjects, actions, and environmental conditions. It is then constrained to adhere to a standardized descriptive style and paragraph structure, supported by in-context examples. The template layout for positive prompt generation is structured as follows:

\begin{appendixprompt}{DIRECTOR: SCRIPT GENERATION}
	\medskip
	\textbf{COMMON ELEMENTS}
	
	\textit{\{Topic-specific subjects, objects, activities, environments, and visual characteristics.\}}
	
	\medskip
	\textbf{SHOT \& CAMERA}
	
	\textit{\{Typical shot types, viewpoints, framing, and camera movements appropriate to the topic.\}}
	
	\medskip
	\textbf{LIGHTING \& SETTING}
	
	\textit{\{Typical lighting conditions, locations, backgrounds, and relevant environmental details.\}}
	
	\medskip
	\textbf{SUBJECT MATTER / SCENARIO TYPES} (you can pick one from the examples below or propose yourself)
	
	\textit{\{Topic-specific scenarios, including the main subjects, actions or interactions, relevant objects, settings, and descriptive keywords.\}}
	
	\medskip
	\textbf{DESCRIPTIVE STYLE}
	\begin{itemize}[leftmargin=*,nosep]
		\item Use topic-appropriate vocabulary: \textit{\{DESCRIPTIVE\_WORDS\_AND\_ACTION\_VERBS\}}.
		\item Describe the main subjects, their actions, and relevant visual details clearly and concretely.
		\item Follow these topic-specific conventions: \textit{\{DETAIL\_AND\_STYLE\_GUIDELINES\}}.
	\end{itemize}
	
	\medskip
	\textbf{STRUCTURE OF EACH DESCRIPTION} (4--6 sentences)
	\begin{enumerate}[leftmargin=*,nosep]
		\item Establish the main subject and setting.
		\item Describe the core action, movement, or interaction.
		\item Add relevant details about appearance, objects, or the progression of the action.
		\item Describe the surrounding environment, lighting, and camera behavior when relevant.
		\item Conclude with the outcome, overall atmosphere, or what the video captures.
	\end{enumerate}
	
	\medskip
	\textbf{TONE}
	\begin{itemize}[leftmargin=*,nosep]
		\item Use objective, observational language without unnecessary emotional exaggeration.
		\item Follow the topic-appropriate tone: \textit{\{TONE\_GUIDELINES\}}.
		\item Write in English. Each description should be a single paragraph of 4--6 sentences.
	\end{itemize}
	
	\medskip
	Some examples of video descriptions are shown below:
	\begin{enumerate}[leftmargin=*,itemsep=2pt,topsep=3pt]
		\item \textit{\{EXAMPLE\_1\}}
		\item \textit{\{EXAMPLE\_2\}}
		\item \textit{\{EXAMPLE\_3\}}
		\item \textit{\{EXAMPLE\_4\}}
		\item \textit{\{EXAMPLE\_5\}}
	\end{enumerate}
	
	Generate one video description now.
\end{appendixprompt}

The complete textual prompt files provided to the Director are included as plain-text assets in the supplementary material.

\subsection{Extended Qualitative and Quantitative Results}
\label{app:extended_results}

This section provides additional qualitative evaluations and visual demonstrations of the proposed framework.

\subsubsection{Per-Domain Results of the Ablation Study}
\label{app:extended_ablation}
Table~\ref{tab:extended_ablation} reports per-domain results for the seven MIL-based configurations in Table~\ref{tab:ablation}, covering all ten TVSum domains. Per-domain results for the SFT baselines are provided separately in Table~\ref{tab:app_sft_tvsum_domains}. Moving from the MIL baseline ($0.768$) through SSL ($0.773$) and static synthesis ($0.778$) to full co-evolution ($0.802$) yields consistent gains on most topics, with the largest jumps on GA ($0.763 \to 0.872$) and BT ($0.785 \to 0.880$). Increasing the synthetic pool further to $K=500$ lowers the average to $0.788$ (e.g., dropping on BK from $0.837$ to $0.785$ and BT from $0.880$ to $0.817$), showing that overly large synthetic pools can tilt the Critic away from real video distributions.

To investigate the effect of extended training duration and multi-round co-evolution, we evaluate variants with 300 GRPO iterations ($R=1$) and two training rounds ($R=2$, 100 iterations per round) on the TVSum dataset. As reported in Table~\ref{tab:rounds_iterations_comparison}, increasing the training iterations from 100 to 300 yields comparable performance ($0.803$ vs. $0.800$), which aligns with the plateauing trend observed in synthetic reward curves. Furthermore, conducting multiple rounds ($R=2$) drops slightly to $0.795$, indicating diminishing visual diversity from lightweight video generators like Wan2.1-1.3B (accelerated by TurboDiffusion) over extended runs. Thus, $R=1$ with 100 iterations is used as the default configuration for our generative co-evolution framework.

\begin{table*}[ht]
	\centering
	\caption{Experimental results on the TVSum dataset (Top-5 mAP). Best and second-best are \textbf{boldfaced} and \underline{underlined}, respectively. Averages are computed from unrounded per-domain scores.}
	\label{tab:extended_ablation}
	\resizebox{\textwidth}{!}{%
		\begin{tabular}{lccccccccccc}
			\toprule
			Method & VT & VU & GA & MS & PK & PR & FM & BK & BT & DS & Average \\
			\midrule
			MLLM + MIL & 0.804 & 0.743 & 0.763 & 0.779 & 0.778 & 0.751 & 0.726 & 0.796 & 0.785 & 0.757 & 0.768 \\
			MLLM + MIL + SSL & 0.832 & 0.720 & 0.784 & 0.799 & 0.822 & 0.744 & 0.738 & 0.817 & 0.754 & 0.723 & 0.773 \\
			Ours (no director update) & 0.830 & 0.713 & 0.845 & 0.774 & 0.783 & 0.701 & 0.772 & 0.781 & 0.845 & 0.738 & 0.778 \\
			Ours (Bag-only Reward) & 0.822 & 0.740 & 0.818 & 0.789 & 0.775 & 0.785 & 0.742 & 0.800 & 0.807 & 0.748 & 0.782 \\
			Ours (Full, 100 clips) & 0.837 & 0.761 & 0.854 & 0.792 & 0.784 & 0.790 & 0.756 & 0.844 & 0.791 & 0.792 & \underline{0.800} \\
			Ours (Full, 300 clips) & 0.824 & 0.741 & 0.872 & 0.788 & 0.806 & 0.725 & 0.758 & 0.837 & 0.880 & 0.787 & \textbf{0.802} \\
			Ours (Full, 500 clips) & 0.835 & 0.742 & 0.862 & 0.812 & 0.779 & 0.723 & 0.734 & 0.785 & 0.817 & 0.797 & 0.788 \\
			\bottomrule
		\end{tabular}%
	}
\end{table*}

\begin{table*}[ht]
	\centering
	\caption{Comparison of different GRPO iterations and training rounds on the TVSum dataset (Top-5 mAP).}
	\label{tab:rounds_iterations_comparison}
	\resizebox{\textwidth}{!}{%
		\begin{tabular}{lccccccccccc}
			\toprule
			Method & VT & VU & GA & MS & PK & PR & FM & BK & BT & DS & Average \\
			\midrule
			Ours (100 clips, R=1, iter 100) & 0.837 & 0.761 & 0.854 & 0.792 & 0.784 & 0.790 & 0.756 & 0.844 & 0.791 & 0.792 & 0.800 \\
			Ours (100 clips, R=1, iter 300) & 0.847 & 0.739 & 0.886 & 0.786 & 0.783 & 0.785 & 0.749 & 0.841 & 0.829 & 0.783 & \textbf{0.803} \\
			Ours (100 clips, R=2, iter 100) & 0.825 & 0.743 & 0.841 & 0.794 & 0.788 & 0.798 & 0.752 & 0.836 & 0.788 & 0.784 & 0.795 \\
			\bottomrule
		\end{tabular}%
	}
\end{table*}

\subsubsection{Highlight Prediction Curves}
\label{app:highlight_prediction}

\begin{figure}[tb]
	\centering
	\includegraphics[width=\linewidth]{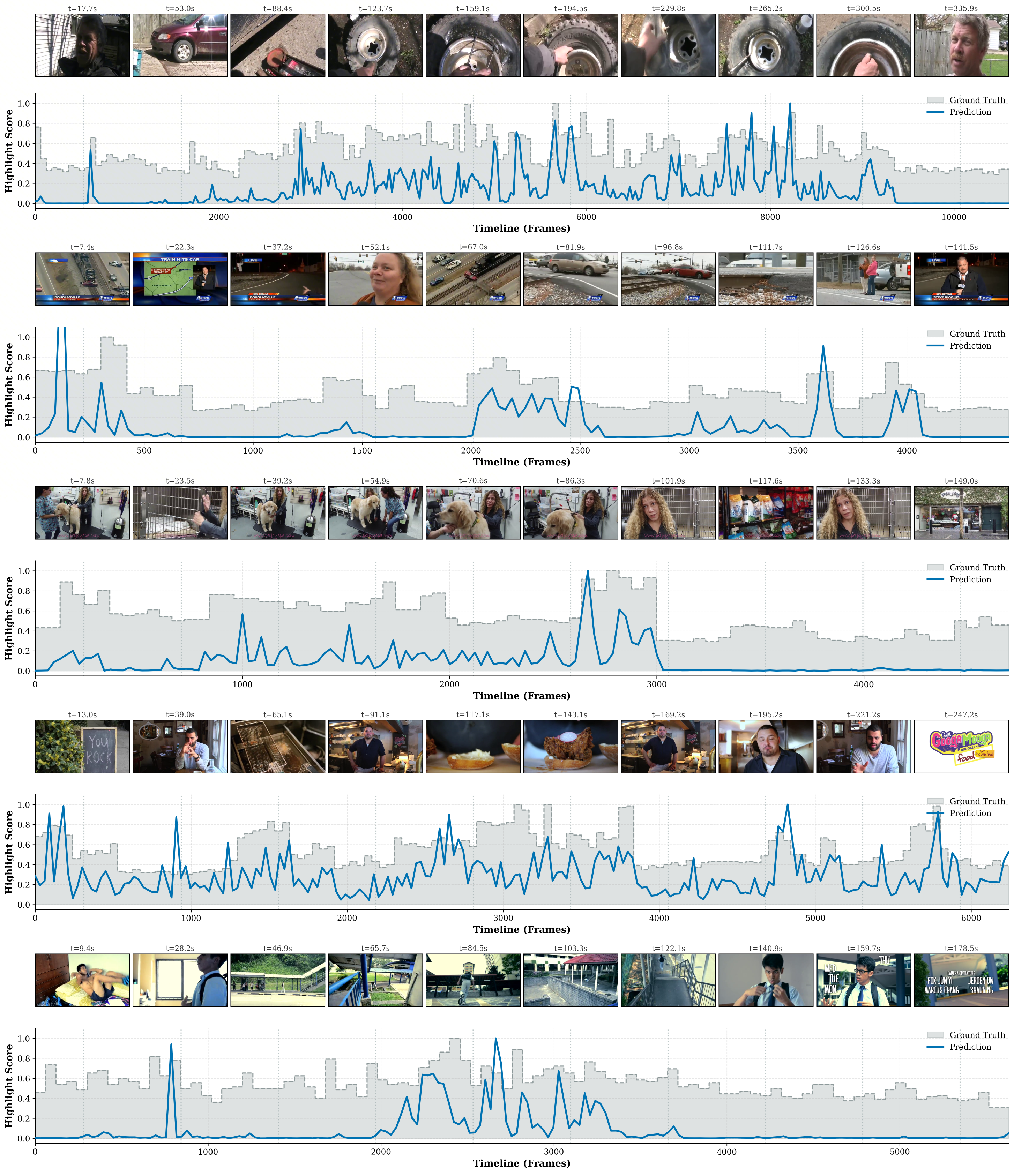}
	\caption{Qualitative highlight prediction curves on the TVSum dataset for topics VT, VU, GA, MS, and PK.}
	\label{fig:qualitative_results_tvsum}
\end{figure}

\begin{figure}[tb]
	\centering
	\includegraphics[width=\linewidth]{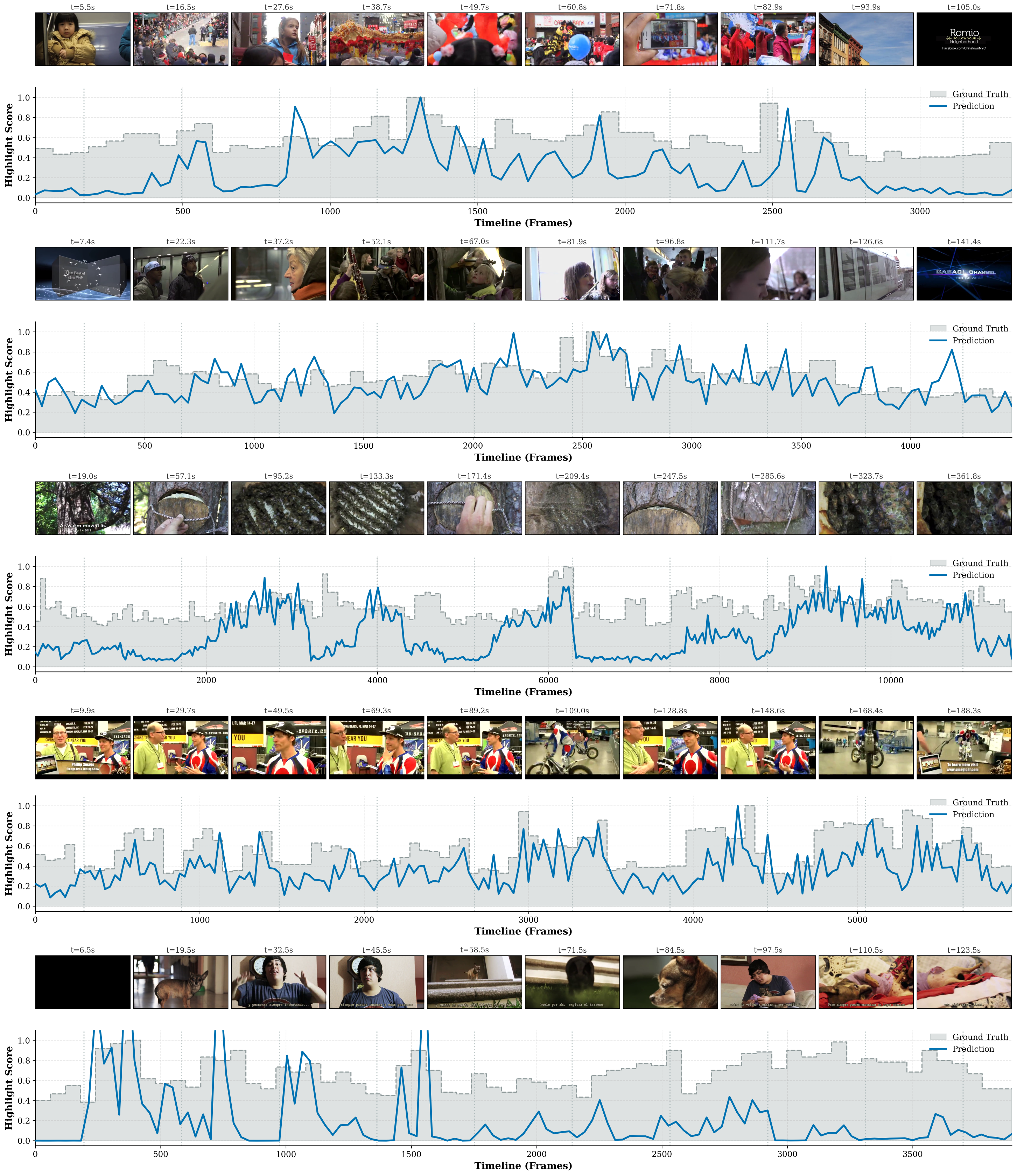}
	\caption{Qualitative highlight prediction curves on the TVSum dataset for topics PR, FM, BK, BT, and DS.}
	\label{fig:qualitative_results_tvsum2}
\end{figure}

\begin{figure}[tb]
	\centering
	\includegraphics[width=0.9\linewidth]{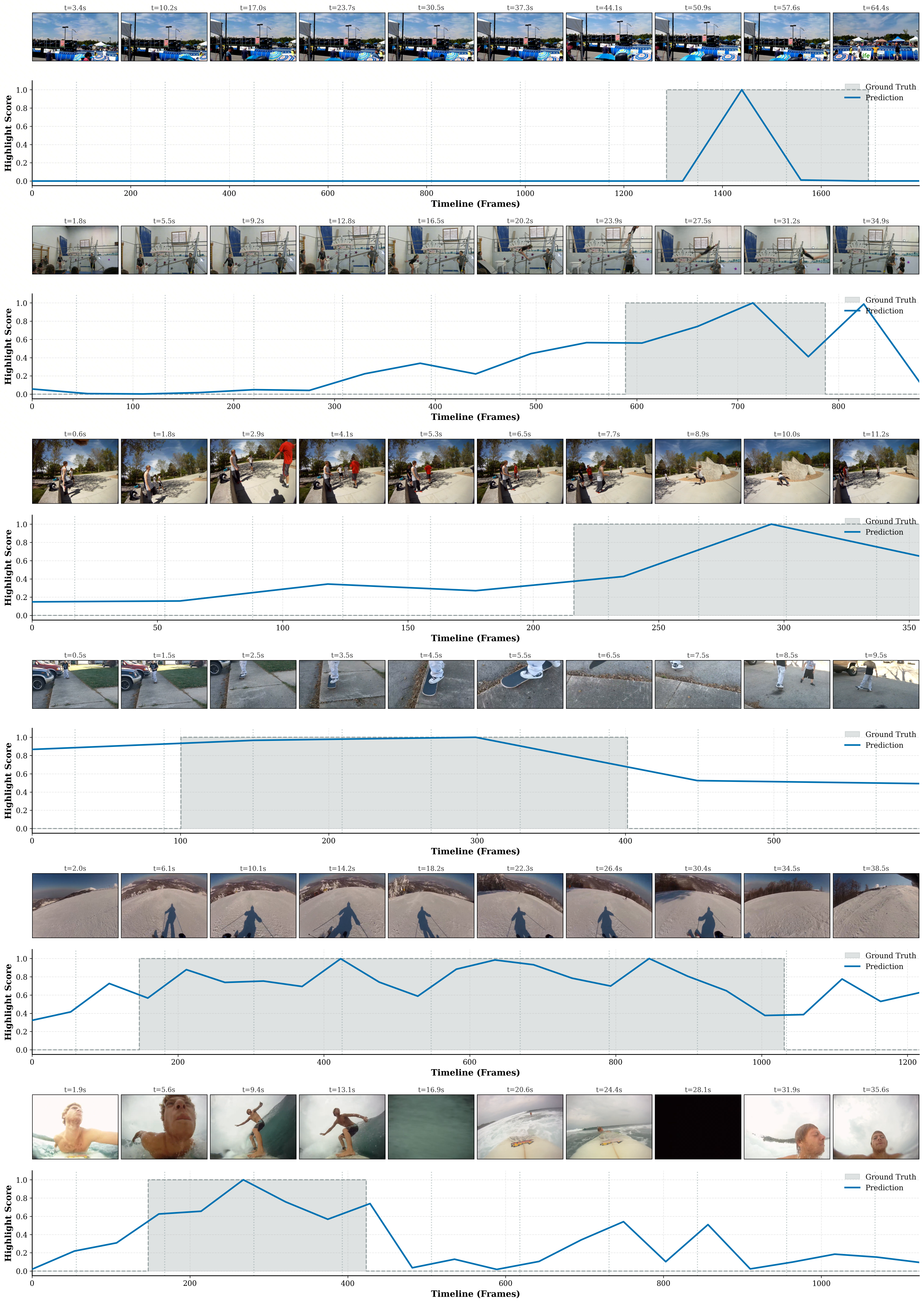}
	\caption{Qualitative highlight prediction curves on the YouTube Highlights dataset across all six categories: dog, gymnastics, parkour, skating, skiing, and surfing.}
	\label{fig:qualitative_results_youtube}
\end{figure}

Figures~\ref{fig:qualitative_results_tvsum}, \ref{fig:qualitative_results_tvsum2}, and \ref{fig:qualitative_results_youtube} present visual comparisons between ground-truth annotations and our predicted segment-level highlight confidence curves on the TVSum and YouTube Highlights datasets. Across both action-driven categories and slower crowd or procedural scenes, the predicted curves generally rise around human-annotated highlight spans and remain low during non-highlight intervals without frame-level supervision.

\subsubsection{Synthesized Scripts and Generated Video Samples}
\label{app:extended_example}

Table~\ref{tab:script_examples} provides representative examples of positive and negative scripts synthesized by the Director across multiple topics. The positive scripts specify concrete visual cues—such as camera angle, lighting, and subject motion—needed for clear video rendering, whereas the negative scripts describe everyday scenes unrelated to the target topic.

\begin{figure}[tbh]
	\centering
	\includegraphics[width=\linewidth]{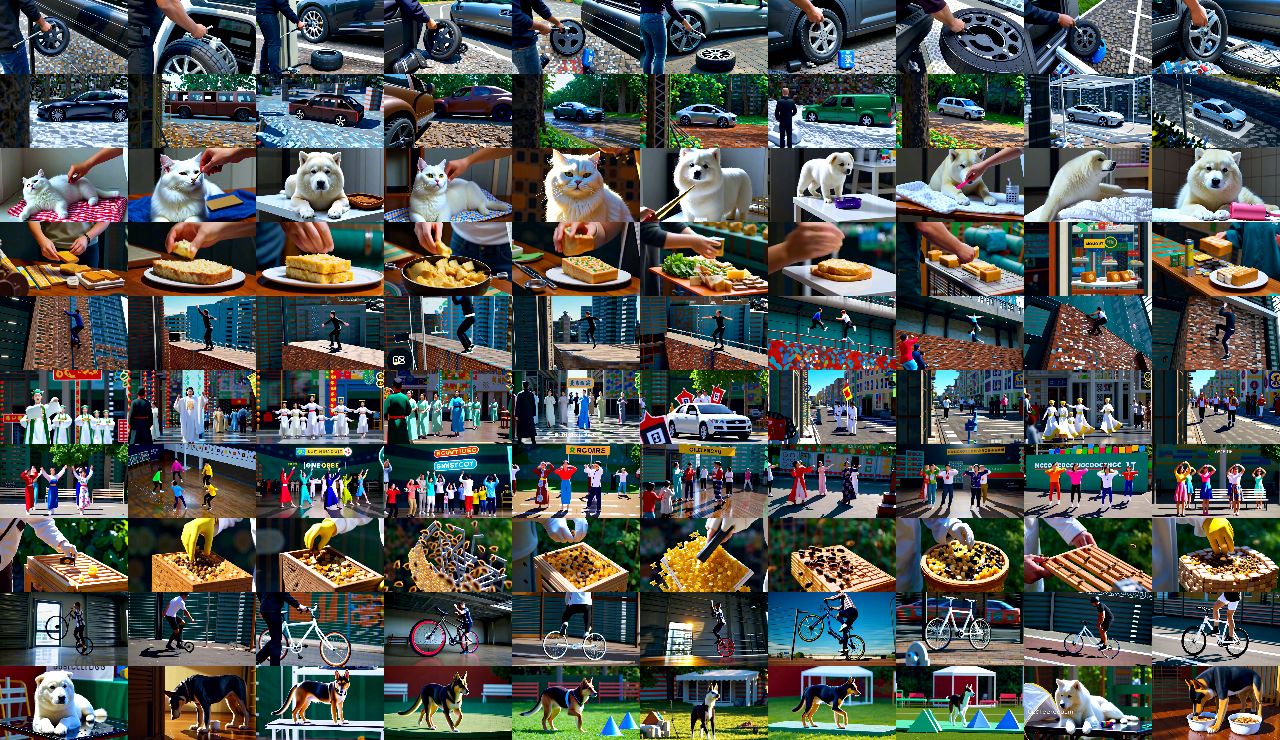}
	\caption{Randomly sampled synthetic video clips generated during training on the TVSum dataset. Each row corresponds to representative clips synthesized for a target topic.}
	\label{fig:synthetic_videos_tvsum}
\end{figure}

\begin{figure}[tbh]
	\centering
	\includegraphics[width=\linewidth]{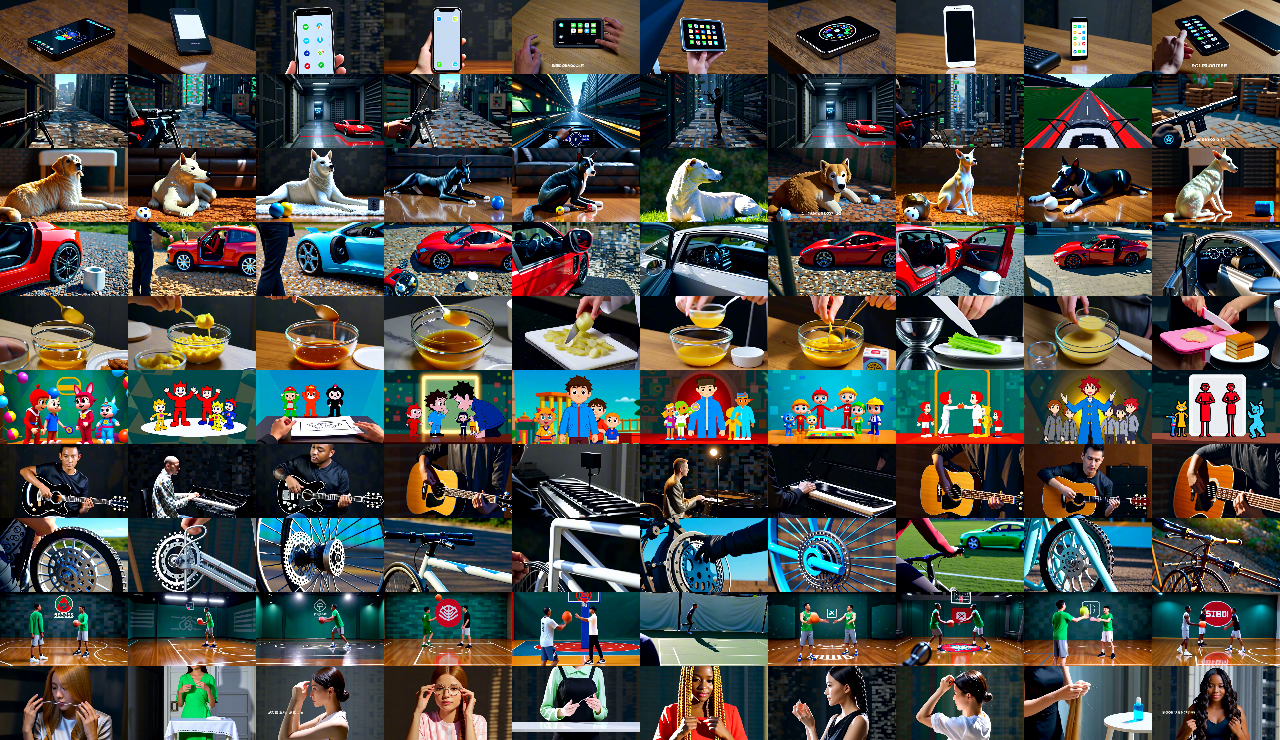}
	\caption{Randomly sampled synthetic video clips generated during training on the MoSu dataset. Each row corresponds to representative clips synthesized for a target topic.}
	\label{fig:synthetic_videos_mosu}
\end{figure}

Figures~\ref{fig:synthetic_videos_tvsum} and \ref{fig:synthetic_videos_mosu} display randomly sampled synthetic video clips generated during training on the TVSum and MoSu datasets, respectively. Conditioned on the synthesized scripts, the video generator produces realistic and semantically aligned clips that help sharpen the Critic's discriminative boundary.

\begingroup
\small
\begin{longtable}{@{}p{0.18\textwidth}p{0.12\textwidth}p{0.62\textwidth}@{}}
	\caption{Examples of synthetic scene scripts generated by the Director model.}
	\label{tab:script_examples}\\
	\toprule
	\textbf{Domain} & \textbf{Condition} & \textbf{Generated Synthetic Script ($z$)} \\
	\midrule
	\endfirsthead
	
	\caption[]{Examples of synthetic scene scripts generated by the Director model (continued).}\\
	\toprule
	\textbf{Domain} & \textbf{Condition} & \textbf{Generated Synthetic Script ($z$)} \\
	\midrule
	\endhead
	\bottomrule
	\endfoot
	\bottomrule
	\endlastfoot
	
	\multirow{2}{*}{\textbf{BK}} & Highlight & \textit{``A close-up shot of a bustling beekeeping activity, with a slow-motion camera capturing the dynamic movement of bees around a hexagonal honeycomb. The bees, with golden-yellow black striped bodies and dark brown fuzzy bodies, are seen densely packed, actively crawling over the cells filled with golden honey and pollen. Their movement is evident as they cluster around the hive, flying in intricate patterns, while some are collecting nectar. The camera maintains a steady, low-angle shot to emphasize the bees' coordinated efforts. The video is shot in natural daylight, highlighting the vibrant colors of the bees and the hive's natural beauty. The setting includes a green grassy field with a wooden fence, while the lighting creates a warm, inviting atmosphere. The video captures the industrious nature of the bees and the harmony of the environment.''} \\*
	\cmidrule(l){2-3}
	& Non-Highlight & \textit{``A serene beach scene with a group of children playing in the sand, surrounded by palm trees and gentle waves. A young girl holds a small toy boat, while adults are fishing nets on the shore. The background is a sunny day with soft lighting, a distant ocean, and a shaded palm grove. The environment is calm and filled with natural beauty.''} \\
	\midrule
	
	\multirow{2}{*}{\textbf{BT}} & Highlight & \textit{``A person in plaid shirt or camouflage patterned attire, wearing dark shorts, performs a bicycle wheelie on a wheelie cycle in a tall, sparsely lit warehouse. The camera follows the rider, capturing their balance as the wheel rises to the ceiling while the rider leans forward, maintaining steadiness with each movement. The background features high ceilings, corrugated metal walls, and open storefronts with cargo stacks, highlighting the warehouse's industrial energy. The wheelie lands smoothly, showing the rider's precision as they steady themselves, while a crowd of onlookers watch from behind metal barriers. The video conveys the thrill of motion and skill, emphasizing athleticism and dynamic energy in a cozy, modern setting.''} \\*
	\cmidrule(l){2-3}
	& Non-Highlight & \textit{``A sunny afternoon in a quiet park where a young child, wearing a bright blue sports jacket, swings with it. The scene features a green tree, a yellow grass field, and a small spring for play. The background adds soft light and a sense of movement, with the child laughing and pointing at things they find.''} \\
	\midrule
	
	\multirow{2}{*}{\textbf{DS}} & Highlight & \textit{``A German Shepherd with a muscular, alert posture stands on a green platform, its black-and-tan coat gleaming under the sun. The handler, a man in orange tracksuit sunglasses, guides the dog with a confident stride, while the dog runs in low crouched position, following a blue cone. Behind it, a red wall and a white tent frame the scene, with a group of spectators seated near the platform. The dog's expressive eyes and wagging tail suggest a sense of purpose, while the background features a pink wall and a framed painting. Text overlays appear in bold, clean font, reading ``DOG'S TALE'' and ``RELATO CANINO,'' emphasizing the dog's joyful energy. The overall atmosphere is calm and focused, capturing the dynamic interaction between the handler and the spirited dog.''} \\*
	\cmidrule(l){2-3}
	& Non-Highlight & \textit{``A serene meadow is depicted with a white-tailed deer grazing. A young woman in a blue dress walks beside the deer, her fingers brushing against its fur. A small red bird watches from a nearby tree. The background is a lush green field with fluffy grass and a nearby stream, filled with natural beauty and quiet tranquility.''} \\
	\midrule
	
	\multirow{2}{*}{\textbf{MS}} & Highlight & \textit{``A close-up shot of a freshly made sandwich, golden-brown on the bread and golden-brown on the sides, appears to be a simple assembly of ingredients. The person, wearing a white shirt with a red tie, carefully arranges a leaf of lettuce, a whole-wheat bun, and a cheese slice on the plate, their hands visible as they layer the sandwich. The camera slowly zooms in on the sandwich, highlighting its crisp texture and vibrant colors, while the kitchen counter is cluttered with tools and ingredients. The scene transitions to a casual atmosphere, capturing the methodical nature of the preparation with a warm, inviting tone.''} \\*
	\cmidrule(l){2-3}
	& Non-Highlight & \textit{``A serene field in the morning, a vibrant green grass surrounded by a cluster of tulips and wildflowers. A young farmer, smiling, stands before a basket of ripe peaches and strawberries, hands guiding them with a small crutch. The scene includes a basket of colorful fruits and a group of children playing with pickling tools, their laughter blending with the music of a nearby tree.''} \\
	
\end{longtable}
\endgroup

\subsection{Environment}
\label{app:reproducibility}

\noindent\textbf{Computing Infrastructure.} The MIL-based training and synthesis pipelines were conducted on a high-performance compute cluster equipped with $4 \times$ NVIDIA A100 (80GB PCIe) GPUs and 512GB System RAM.

\noindent\textbf{Software Environment.} The SFT baselines (Appendix~\ref{app:sft}) are fine-tuned using \texttt{ms-swift} v4.0.4. For the MIL-based experiments and video synthesis, code is implemented using Python 3.11.2, PyTorch v2.7.1, HuggingFace Transformers v4.57.6, and HuggingFace TRL (Transformer Reinforcement Learning) v0.29.1. Video generation acceleration for Wan2.1-1.3B is compiled using the official TurboDiffusion release with NVIDIA Driver version 535.261.03 and CUDA 12.6.
\end{document}